\documentclass[letterpaper,journal]{IEEEtran}
\usepackage{amsmath,amsfonts}
\usepackage{algorithmic}
\usepackage{algorithm}
\usepackage{array}
\usepackage[caption=false,font=normalsize,labelfont=sf,textfont=sf]{subfig}
\usepackage{textcomp}
\usepackage{stfloats}
\usepackage{url}
\usepackage{verbatim}
\usepackage{graphicx}
\usepackage{cite}
\usepackage{multirow}
\usepackage{xcolor}
   
\newcommand{\mycomment}[1]{}
\begin{document}
\bstctlcite{IEEEexample:BSTcontrol}

\title{Design, Modeling, and Experimental Characterization of a Robotic Transcatheter Delivery System for Aortic Valve Replacement}

\author{Harith S. Gallage, Nazia H. Dana, Ismail A. Auta and Ronghuai Qi*
\thanks{This work was supported in part by the Faculty Top Tier Doctoral Graduate Research Assistantship (TTDGRA) Award from the University of Nevada, Las Vegas, NV, USA. *Ronghuai Qi is the corresponding author.

The authors are with the Robotics and Healthcare Systems (RoboHS) Laboratory, Department of Mechanical Engineering, University of Nevada, Las Vegas (UNLV), Las Vegas, NV, USA. (e-mail: gallage@unlv.nevada.edu, danan3@unlv.nevada.edu, auta@unlv.nevada.edu and ronghuai.qi@unlv.edu).
}}

\markboth{}{}

\maketitle

\begin{abstract}

Accurate positioning of the delivery catheter is a prerequisite for commissural and coronary alignment in transcatheter aortic valve replacement (TAVR), whereas final positioning on commercial platforms is still done manually. This work presents a prototype robotic transcatheter delivery system featuring an omnidirectional bending joint, an adaptive grasping prismatic joint, and a compact actuation system. Geometric and compliance-corrected kinematic models that incorporate backlash and a modified Prandtl--Ishlinskii (MPI) hysteresis model are developed for robot pose prediction and feedforward control. The MPI model interpolates loops identified at calibrated bending directions, capturing the direction-dependent hysteresis of the omnidirectional joint, whose compliance is calibrated per direction by the octant lookup. The proposed models are evaluated in open-loop bench experiments, including forward, inverse, and task-space experiments, both with and without a commercial balloon catheter. With the catheter, the hysteresis-compensated inverse model followed the measured bending loop with a root mean square error (RMSE) $<3.6^{\circ}$ and a mean absolute error (MAE) $<2.8^{\circ}$, and settled within $1.9^{\circ}$ of the commanded bending plane once the strokes were established. In leave-one-out tests, the MPI model outperformed a classical Prandtl--Ishlinskii model in every calibrated bending direction.

\end{abstract}


\section{Introduction}

\IEEEPARstart{A}{ortic} stenosis is a common and serious disease among older adults in the United States. Transcatheter aortic valve replacement (TAVR) has become a leading minimally invasive treatment with the prosthetic valve most often delivered via transfemoral access \cite{7aortic}. The need for precisely controlled valve deployment is highlighted by the fact that misalignment can impair valve hemodynamics and durability making future coronary access more difficult and increasing the risk of complications like coronary obstruction \cite{9predictive}. Even with emerging robotic assistance, achieving precise alignment is still clinically difficult \cite{mdcvj}.

In transfemoral TAVR, the delivery catheter crosses the aortic arch and must align coaxially with the aortic annulus, whose angulation averages about $48^{\circ}$ and can approach $90^{\circ}$ in an extreme horizontal aorta~\cite{polat2025increased}, \cite{liang2025transcatheter}. The catheter then travels along the ascending aorta, whose median length between the sinotubular junction and the brachiocephalic trunk is $66$--$71~\mathrm{mm}$ in healthy adults~\cite{kruger2016}. Therefore, the distal joint should bend up to $90^{\circ}$ in any bending plane, and the prismatic joint should advance the catheter over a distance of approximately $70~\mathrm{mm}$.

The robotic systems in~\cite{toward} and~\cite{compact} were developed for mitral valve implantation and use two tendons for bidirectional bending. The proposed design uses four tendons to bend in any plane and an adaptive grasping prismatic joint to extend the catheter beyond a single stroke. Omnidirectional bending also introduces direction-dependent compliance and backlash which this work models alongside joint hysteresis.

\begin{figure}
    \centering
    \includegraphics[width=1\linewidth]{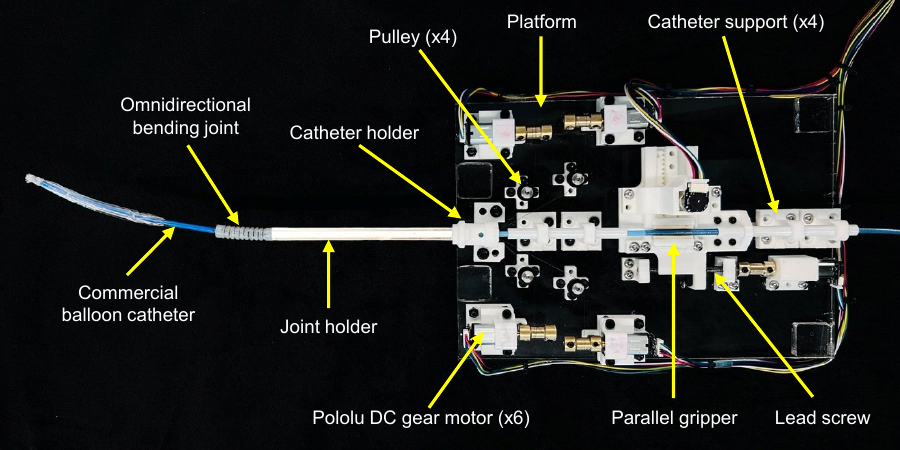}
    \caption{Robotic transcatheter delivery system for aortic valve replacement.}
    \label{fig:TAVR}
    \vspace{-0.5cm}
\end{figure}

As illustrated in Fig.~\ref{fig:TAVR}, the proposed prototype robotic TAVR system consists of an omnidirectional bending joint, a prismatic joint and a compact actuation system of $215 \times 150 \times 85~\mathrm{mm}$. The bending joint consists of eight concentrically aligned disks held in contact and actuated by four superelastic Nitinol tendons of $0.16~\mathrm{mm}$ diameter. It accommodates a commercially available Edwards balloon catheter (Edwards Lifesciences, USA) of $3.2~\mathrm{mm}$ diameter and $130~\mathrm{cm}$ length.

The main contributions of this paper are summarized as follows:
\begin{itemize}
  \item Design a robotic transcatheter for TAVR with omnidirectional bending and
  adaptive-grasping prismatic joints driven by a compact actuation system;

  \item Develop geometric and compliance-corrected kinematic models with a modified octant lookup that calibrates compliance and backlash at discrete bending directions;
   \item Propose an MPI hysteresis model whose identified loops are interpolated across bending directions and inverted for direction-dependent feedforward control;

  \item Experimentally evaluate the forward, inverse and task-space models
  in configurations with and without the catheter.

\end{itemize}


The scope of this work is the design, modeling and bench characterization of the prototype; anatomical validation is left to future work. The paper is organized as follows: Section~\ref{sec:Related Work} reviews related work, Section~\ref{sec:Mechanical Design} describes the system design, Section~\ref{sec:Modeling} presents the models, Section~\ref{sec:Results} reports the results, Section~\ref{sec:Discussion} discusses the limitations and the path to clinical use. Finally, Section~\ref{sec:Conclusions} summarizes the conclusions  and future work.

\vspace{-0.1cm}
\section{Related Work}
\label{sec:Related Work}
\begin{figure}
    \centering
    \includegraphics[width=1\linewidth]{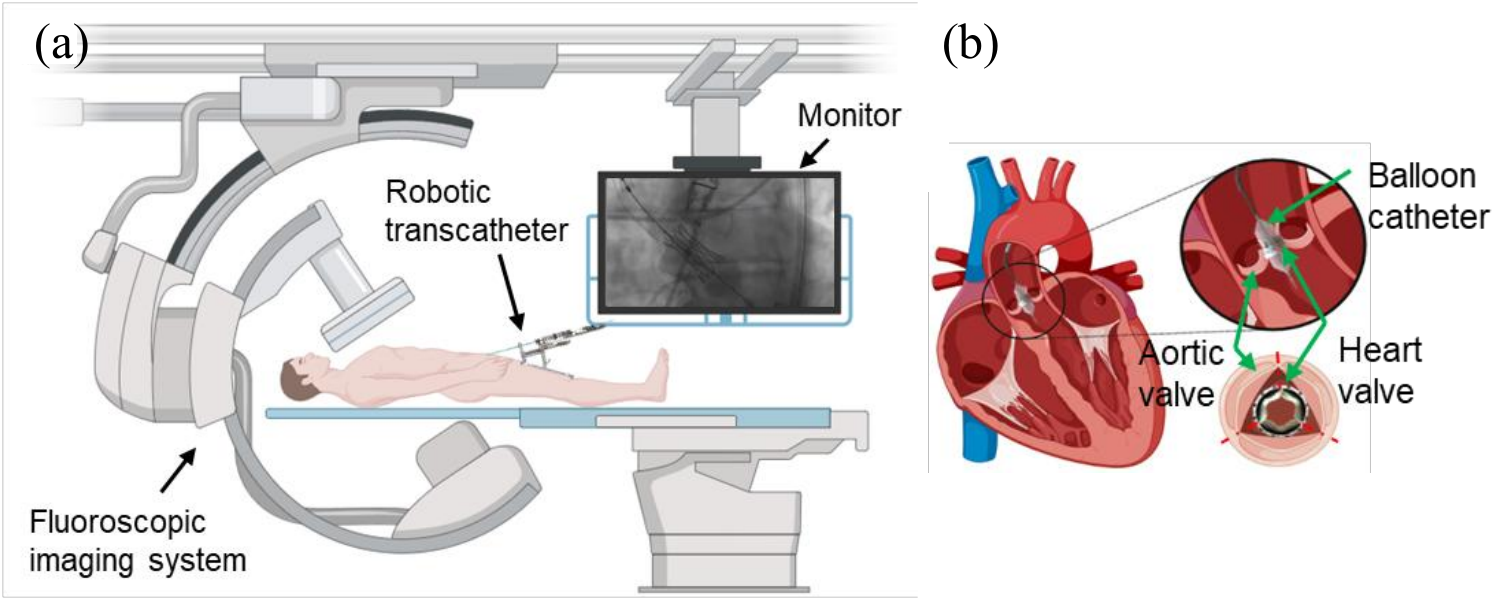}
    \caption{(a) Concept of the proposed entire robotic TAVR system, and (b) illustration of the insertion and deployment of robotic TAVR.}
    \label{fig:intro}
    \vspace{-0.5cm}
\end{figure}

Over the past decade, TAVR has been transformed from a novel option for critical patients into a widely adopted therapy across diverse patients \cite{davidson}. The procedure remains manual rather than fully automated, despite these advancements \cite{mdcvj}. Full automation remains constrained primarily by safety concerns arising from the uncertainty of patient-specific anatomy and motion. Furthermore, limited intra-procedural sensing and non-ideal instrument dynamics make fail-safe autonomous deployment difficult \cite{mdcvj,frobt,sheath}. Robotic systems offer precise control for inserting, rotating and steering the catheter and for inflating balloons \cite{mdcvj}. However, the clinicians still hold the control and must explicitly approve and manage all the critical steps \cite{mdcvj, frobt}. Even prototypes that incorporate high automation are still operated under teleoperation or supervised modes with immediate  manual override \cite{frobt, sheath}. Magnetic resonance imaging (MRI) \cite{nihm} and fluoroscopy \cite{frobt} guidance are used for imaging and visualizing the vascular environment of the TAVR processes (see Fig.~\ref{fig:intro} (a)).

To date, few robotic TAVR systems have been reported. Among these, Chan et al. developed a pneumatically actuated, real-time MRI-guided robotic TAVR system for in vivo deployment in a swine model \cite{nihm}. Recently, the first robot assisted  transcatheter aortic valve implantation (TAVI) in a porcine model was reported using Caranx Medical's AI-supported TAVIPILOT platform, which assists from preprocedural planning to valve placement \cite{current}. The main issues of these existing systems lie in gaining accurate and repeatable valve positioning.

Tendon-driven continuum delivery sheaths have been demonstrated for aortic valve interventions, using two antagonistic tendon pairs to actuate a 2-DOF articulating tip with kinematic mappings from pulley motion to curvature and bend plane for precise distal steering \cite{sheath}. Tendon-driven robotic mechanisms are commonly employed in transcatheter mitral valve replacement (TMVR) \cite{compact, Tmech}. Tendon actuation is compact and transmits large forces to the tip, which suits catheter steering. Variable-stiffness materials need heat or high voltage and added friction mechanisms increase size, whereas ball-and-socket joints can be locked by their inherent friction~\cite{s415}. Magnetic actuation steers the catheter remotely, but its forces are generally small, which limits stability during contact with tissue and channel walls \cite{Advanced}.

Hysteresis in tendon-driven catheters arises mainly from friction along the tendon path. Wang and Dupont compared backlash, Prandtl--Ishlinskii (PI), long short-term memory (LSTM) and gated recurrent unit (GRU) models for a single-tendon catheter \cite{wang2024comparison}. Gao et al. compensated configuration-dependent tendon--sheath hysteresis without distal sensing \cite{11024203}, and Deng et al. combined a Koopman-operator model with feedforward and linear quadratic regulator (LQR) feedback control \cite{deng2025koopman}. Generalized PI models replace the linear backbone of the classical PI model with an envelope function to capture saturation \cite{aljanaideh2009generalized}, and such a model was recently extended to a tendon-driven retinal surgery robot \cite{yue2025extended}. These models mainly address a single actuation direction, whereas the loop of an omnidirectional joint also changes with the bending plane. The MPI model of this work therefore interpolates the identified loops across bending directions.

\section{System Design}
\label{sec:Mechanical Design}
The proposed robotic TAVR system consists of an omnidirectional bending joint and a prismatic joint with adaptive grasping, each driven by compact actuation mechanisms (Fig.~\ref{fig:TAVR}). The actuation mechanisms are primarily fabricated from 3D printed polylactic acid (PLA) components.

\vspace{-0.15cm}
\subsection{Omnidirectional Bending Joint}

\begin{figure}[t]
    \centering
    \vspace{-0.7cm}
    \includegraphics[width=0.95\linewidth]{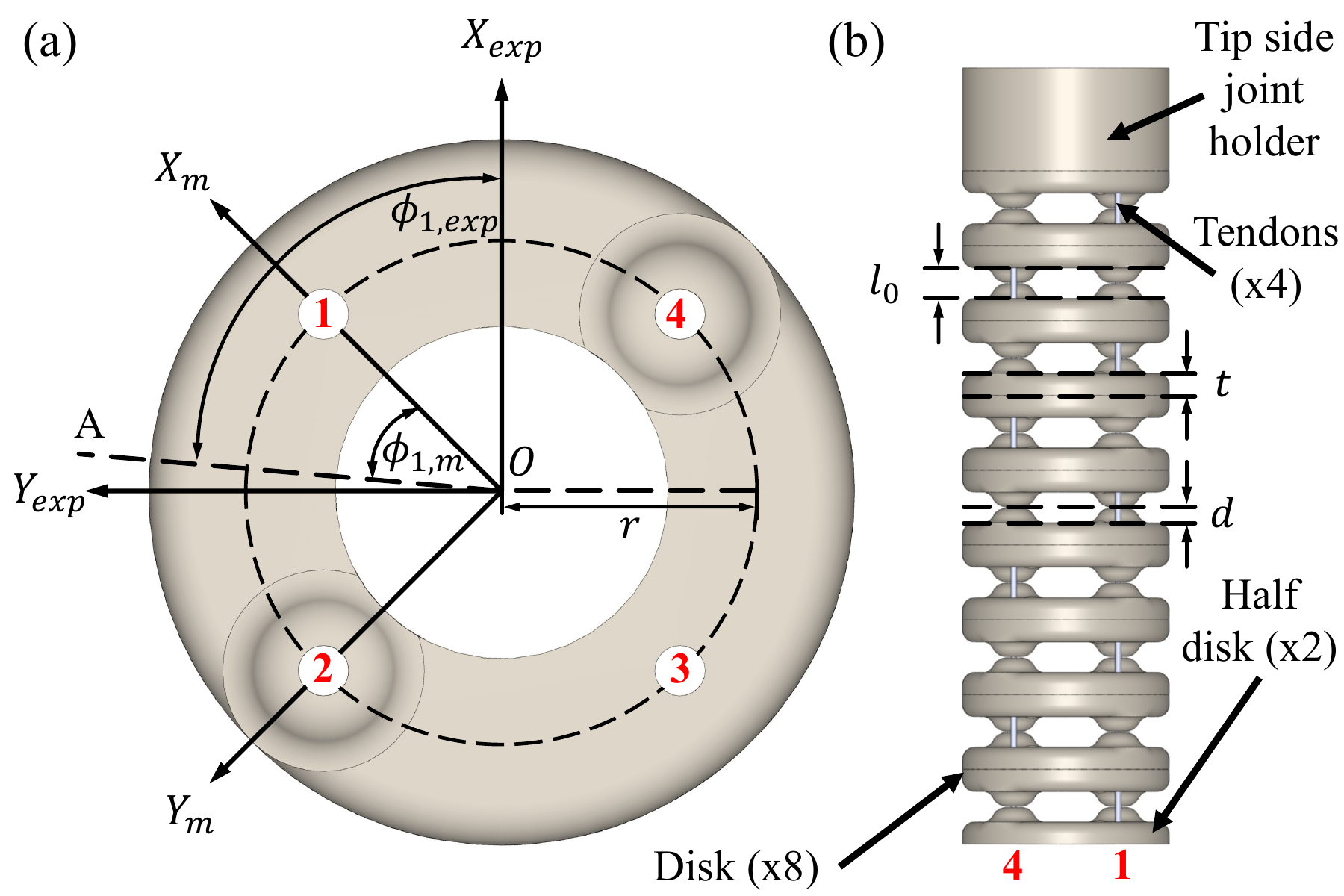}
    \vspace{-0.3cm}
    \caption{Design of the omnidirectional bending joint, (a) disk face indicating the tendon numbering, the model and experimental frames, and the bending plane angles $\phi_\mathrm{1,m}$ and $\phi_\mathrm{1,exp}$, and (b) main components and dimensions of the bending joint at home/straight configuration.}
    \label{fig:omni-joint}
    \vspace{-0.2cm}
\end{figure}

The bending joint has an outer diameter of $7\,\mathrm{mm}$. Four tendons are routed at a constant radius of $r = 2.5\,\mathrm{mm}$ and spaced $90^\circ$ apart, as shown in Fig.~\ref{fig:omni-joint}(a). Each disk carries four rounded bosses at the tendon holes, at holes 2 and 4 on the face shown in Fig.~\ref{fig:omni-joint}(a) and at holes 1 and 3 on the opposite face. Adjacent spaces therefore pivot about orthogonal axes, which enables omnidirectional bending. As shown in Fig.~\ref{fig:omni-joint}(b), the joint consists of eight disks, two half disks, four tendons and a tip-side joint holder. The tip-side joint holder anchors the distal ends of the four tendons
and thereby transmits the tendon tension to the joint. The half disks were machined from Nylon~6/6 on a Pocket NC V2-10 CNC mill (Penta Machine Co., USA), and each disk was formed by bonding two half disks together. Opposing tendons are actuated antagonistically, with one tendon pulled while the opposing tendon is released. Each tendon is driven by a $380:1$ DC gear motor (Pololu Corp., USA) through a spool and guide pulleys, as shown in Fig.~\ref{fig:Actuation System}(a). The maximum stroke of $3.5~\mathrm{mm}$ is a small fraction of one spool revolution $(59 ^\circ)$, so the tendon winds in a single layer and the stroke stays proportional to the motor angle.

\vspace{-0.15cm}
\subsection{Prismatic Joint with Adaptive Grasping}
\begin{figure}[t]
    \centering
    \includegraphics[width=0.95\linewidth]{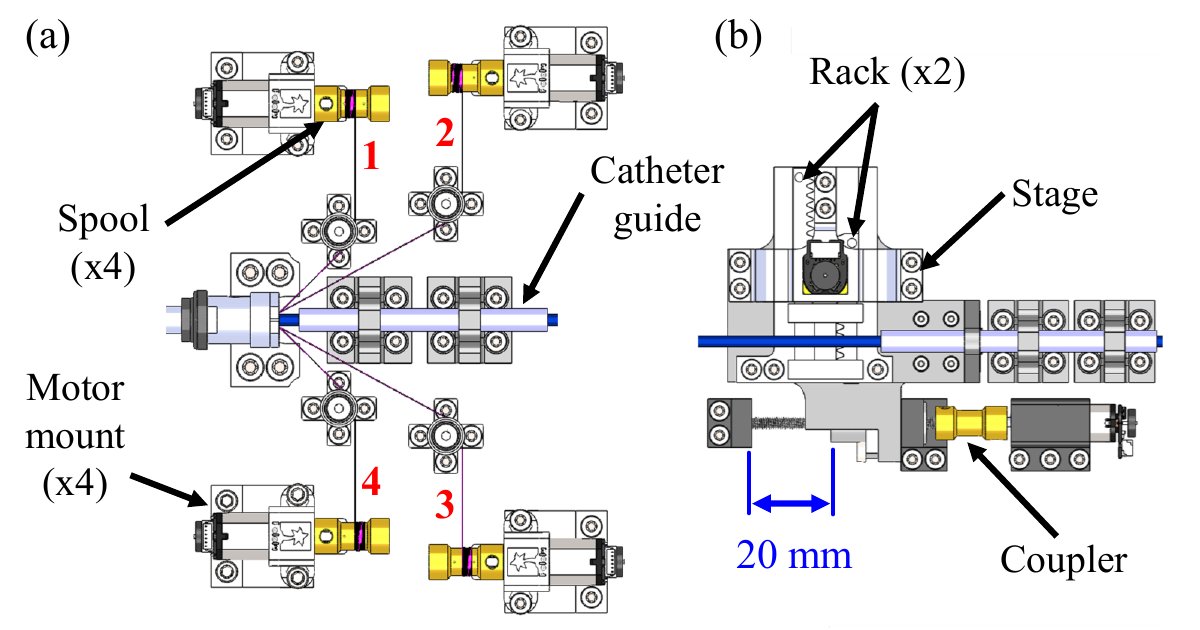}
    \caption{Compact actuation system of the robot. (a) bending joint actuation mechanism, and (b) adaptive grasping prismatic joint actuation mechanism.}
    \label{fig:Actuation System}
    \vspace{-0.5cm}
\end{figure}

Catheter grasping is achieved with a parallel two-jaw gripper actuated by a dual rack and single pinion mechanism as shown in Fig.~\ref{fig:Actuation System}(b). Prismatic motion is generated by a lead-screw stage with an adjustable stroke of up to $20\,\mathrm{mm}$ per cycle. Grasping is adaptive in that repeated grasp-and-advance cycles with an adjustable stroke extend the catheter beyond a single stroke, so the required $70\,\mathrm{mm}$ extension takes at least four cycles of the lead-screw stage. Two $1000:1$ DC gear motors (Pololu Corp., USA) are used for actuation: one for the gripper and one for the
lead-screw stage.

\section{Modeling}
\label{sec:Modeling}

The models in this section predict the tendon-driven continuum robot's bending and catheter advancement and provide the feedforward stroke commands required to position the catheter accurately. Let $(X_{\mathrm{m}},Y_{\mathrm{m}},Z_{\mathrm{m}})$ denote the model frame and $(X_{\mathrm{exp}},Y_{\mathrm{exp}},Z_{\mathrm{exp}})$ the experimental frame, obtained by rotating the model frame $45^{\circ}$ clockwise about the common $Z$ axis, as shown in Fig.~\ref{fig:omni-joint}(a). The bending plane $\phi_{1}$ is the angle that the bending joint tip, projected onto the $XY$ plane of the base disk, makes about the base origin, measured counter-clockwise from the $X$ axis of the frame in which it is expressed, giving

\begin{equation}
\phi_{1,\mathrm{exp}} = \phi_{1,\mathrm{m}} + 45^{\circ}.
\label{eq:frame}
\end{equation}

\noindent All models are formulated in the model frame. The experimental
frame is used to index the modified octant lookup, to specify
inverse-kinematic targets, and to report results.

\subsection{Geometric Forward Kinematic (GFK) Model}
\label{sec:fk}

\begin{figure*}[!t]
\centering
\includegraphics[width=\textwidth]{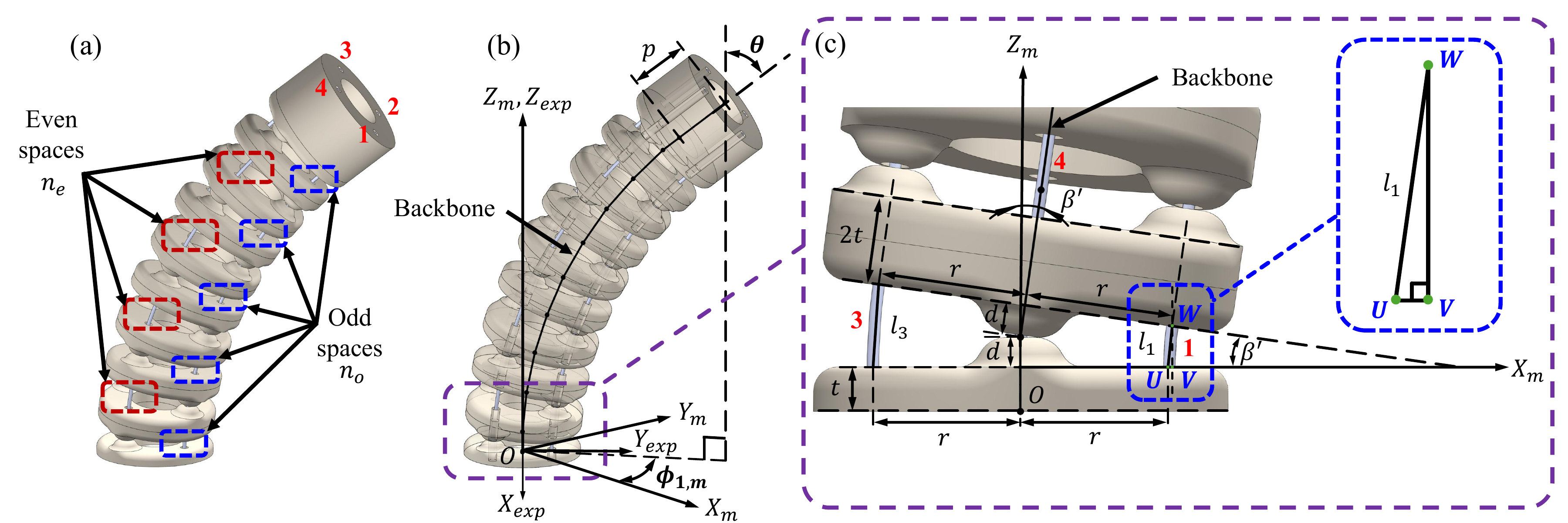}
\caption{Schematic of the bending joint in the without-catheter configuration ($\phi_{\mathrm{1,m}}=39.07^{\circ}, \theta=51.18^{\circ},\beta=8^{\circ}, \alpha=-8^{\circ}$), (a) solid model of the bent joint indicating the tendon numbering and the odd and even bending spaces, (b) transparent model of the bent joint indicating the backbone, frames, bending plane and bending angle, and (c) first bending space, which rotates about the $Y_{\mathrm{m}}$ axis.}
\label{fig:joint}
\end{figure*}

The GFK model is a discrete joint-level model. Each bending space is treated as a rigid revolute joint at the boss contact. A constant-curvature model is not used, since the disks pivot at
discrete point contacts about alternating orthogonal axes. Tendons 1 and 3 lie on $X_{\mathrm{m}}$ and tendons 2 and 4 on $Y_{\mathrm{m}}$, with boss height $d=0.5~\mathrm{mm}$ and disk half-thickness $t=0.75~\mathrm{mm}$ (Figs.~\ref{fig:omni-joint}(a)--(b)). The strokes $\Delta l_{1}$ and $\Delta l_{2}$ are commanded, with positive values releasing a tendon and negative values pulling it, and the antagonistic strokes $\Delta l_{3}$ and $\Delta l_{4}$ follow from the geometry. The chain contains $n_{e}=4$ even and $n_{o}=5$ odd bending spaces, $N=9$ in total (Fig.~\ref{fig:joint}(a)). Fig.~\ref{fig:joint}(b) defines the bending angle $\theta$, the angle between the base and tip $Z$ axes and the distance $p$ from the bending joint tip to the catheter tip, comprising the tip-side joint holder and the prismatic extension. Each space contributes a share of $\theta$, as illustrated for the first space in Fig.~\ref{fig:joint}(c).

Each commanded stroke is distributed uniformly over the
spaces its tendon actuates,

\begin{equation}
l_{1} = l_{0} + \frac{\Delta l_{1}}{n_{o}},
\qquad
l_{2} = l_{0} + \frac{\Delta l_{2}}{n_{e}},
\label{eq:fk-lengths}
\end{equation}

\noindent with $l_{0}=2d=1~\mathrm{mm}$ the nominal length per
space, for which Eq.~\eqref{eq:fk-zeta} returns zero
bend. Writing $UV$ and $VW$ in terms of $r$, $d$ and the disk tilt $(\beta')$, and
applying Pythagoras' theorem to the triangle $UVW$ in
Fig.~\ref{fig:joint}(c) with $l_{1}=UW$, gives the parameters

\begin{equation}
D_{g} = 2\sqrt{\left(2rd\right)^{2} + \left(r^{2}-d^{2}\right)^{2}},
\qquad
\gamma = \tan^{-1}\left(\frac{r^{2}-d^{2}}{2rd}\right),
\label{eq:fk-D}
\end{equation}

\noindent and the per-space bend magnitude produced by
a tendon length of that space $l$ under stroke $\Delta l$ is

\begin{equation}
\zeta\!\left(l,\Delta l\right) =
\begin{cases}
\sin^{-1}\!\left(\dfrac{l^{2}-2r^{2}-2d^{2}}{D_{g}}\right) + \gamma,
  & \Delta l > 0,\\[3mm]
\sin^{-1}\!\left(\dfrac{2r^{2}+2d^{2}-l^{2}}{D_{g}}\right) - \gamma,
  & \Delta l \le 0,
\end{cases}
\label{eq:fk-zeta}
\end{equation}

\mycomment{
\noindent the argument of $\sin^{-1}(\cdot)$ being clamped to $[-1,1]$.
With $\beta' = \zeta(l_{1},\Delta l_{1})$ and
$\alpha' = \zeta(l_{2},\Delta l_{2})$, the opposing tendon lengths follow
from the same geometry on the compression side,}

\noindent the argument of $\sin^{-1}(\cdot)$ being clamped to $[-1,1]$.
The tilt $\alpha'$ follows from the same construction for tendons~2 and~4 in the $Y$--$Z$ disk plane of the even spaces, with the same $D_{g}$ and $\gamma$.
With $\beta' = \zeta(l_{1},\Delta l_{1})$ and
$\alpha' = \zeta(l_{2},\Delta l_{2})$, the opposing tendon lengths follow
from the same geometry on the compression side,

\begin{equation}
l_{j+2} = l_{j} - \operatorname{sgn}\!\left(\Delta l_{j}\right)
          \frac{2r\sin\eta_{j}}{\cos\!\left(\eta_{j}/2\right)},
\qquad j = 1,2,
\label{eq:fk-l34}
\end{equation}

\noindent with $\eta_{1}=\beta'$ and $\eta_{2}=\alpha'$,
and inverting Eq.~\eqref{eq:fk-lengths} gives

\begin{equation}
\Delta l_{3} = \left(l_{3}-l_{0}\right) n_{o},
\qquad
\Delta l_{4} = \left(l_{4}-l_{0}\right) n_{e}.
\label{eq:fk-d34}
\end{equation}

Since Eq.~\eqref{eq:fk-zeta} returns a magnitude,
direction is assigned by the sign of the commanded stroke,

\begin{equation}
\alpha = \operatorname{sgn}\!\left(\Delta l_{2}\right)\left|\alpha'\right|,
\qquad
\beta = -\operatorname{sgn}\!\left(\Delta l_{1}\right)\left|\beta'\right|,
\label{eq:fk-signed}
\end{equation}

\noindent where $\alpha$ and $\beta$ are zero when the corresponding
stroke is zero. The minus sign on $\beta$ arises because a positive stroke
on tendon~1 bends the joint toward $-X_{\mathrm{m}}$, opposite to a
positive rotation about $Y_{\mathrm{m}}$.

Bending propagates as alternating rotations
$R_{x}(\alpha)$ and $R_{y}(\beta)$ separated by translations $T_{z}(L)$
along the local $Z$ axis,

\begin{equation}
Q_{k} =
\begin{cases}
R_{y}(\beta),  & k \text{ odd},\\
R_{x}(\alpha), & k \text{ even},
\end{cases}
\qquad
L_{k} =
\begin{cases}
2\left(t+d\right), & k < N,\\
t+d,               & k = N,
\end{cases}
\label{eq:fk-QkLk}
\end{equation}

\noindent the last step being halved at the joint
exit. The base-to-tip transform is the ordered product

\begin{equation}
T_{\mathrm{final}}
  = T_{z}\!\left(t+d\right)
    \left[\prod_{k=1}^{N}
    Q_{k}\,T_{z}\!\left(L_{k}\right)\right]
    T_{z}(p),
\label{eq:fk-final}
\end{equation}

\noindent with factors ordered in increasing $k$.
Omitting $T_{z}(p)$ gives the bending tip transform $T_{\mathrm{bend}}$,
with position $P_{\mathrm{bend}}=[x_{b},y_{b},z_{b}]^{\!\top}$ and
rotation $R_{\mathrm{bend}}$, from which

\begin{equation}
\theta = \cos^{-1}\!\left(\left[R_{\mathrm{bend}}\right]_{3,3}\right),
\qquad
\phi_{1,\mathrm{m}} = \operatorname{atan2}\!\left(y_{b},\,x_{b}\right),
\label{eq:fk-pose}
\end{equation}

\noindent where $\phi_{1,\mathrm{m}}$ is wrapped to
$[0,2\pi)$ and set to zero in the straight configuration.

A cubic spline $q(s)$, parameterized by cumulative
chord length $s$, is fitted through the $N+1$ disk centers of
Eq.~\eqref{eq:fk-final}, and its derivatives are evaluated by central
differences,

\begin{equation}
\kappa(s) =
\frac{\left\|q'(s) \times q''(s)\right\|}
     {\left\|q'(s)\right\|^{3}}.
\label{eq:fk-kappa}
\end{equation}

\noindent The mean of Eq.~\eqref{eq:fk-kappa} over the interior samples is the geometric reference curvature $K_{g}$. $K_{g}$ serves as a scalar measure of bend for the
compliance correction, and the pose is obtained from the discrete
chain of Eq.~\eqref{eq:fk-final}.

Backlash is incorporated as an offset applied to the commanded
strokes,

\begin{equation}
\mathcal{B}(\Delta l) =
\begin{cases}
\Delta l - H, & \Delta l > 0,\\
\Delta l + H, & \Delta l < 0,\\
0,     & \Delta l = 0,
\end{cases}
\label{eq:hyst-map}
\end{equation}

\noindent which displaces each stroke toward the origin by the backlash width $H$. The offset applies to the bending-angle path, and the bending plane is evaluated from the unshifted strokes. The resulting loop has constant width, and Section~\ref{sec:mpi} treats the direction-dependent loop shape.

\subsection{Compliance-corrected Forward Kinematic (CFK) Model}
\label{sec:mechanics}

The geometric curvature $K_{g}$ assumes inextensible tendons and frictionless contacts. The CFK model reduces it to the achievable curvature $K_{f}$ by balancing the actuation moment against the disk stack's bending stiffness, using a compliance coefficient $n_{c}$ and the backlash width $H$. Both are retrieved from a modified octant lookup. The commanded strokes determine the octant, and the coupling ratio

\begin{equation}
c = \frac{\min\!\left(\left|\Delta l_{1}\right|,\left|\Delta l_{2}\right|\right)}
         {\max\!\left(\left|\Delta l_{1}\right|,\left|\Delta l_{2}\right|\right)},
\label{eq:oct-c}
\end{equation}

\noindent taken as unity when both strokes are zero, indexes an interpolation within it. The bending plane in the experimental frame, Eq.~\eqref{eq:frame}, identifies the octant, evaluated with the GFK model
so it is known before the correction is applied. The calibrated bending directions set the octant boundaries rather than equal angular division.
Each octant $m$ carries calibration knots $\{c_{m,q},n_{c,m,q},H_{m,q}\}$ spanning $c\in[0,1]$, calibrated manually against measured $\theta$ over the larger-magnitude stroke (Section~\ref{oct:experiment}), and the active octant $m^{\ast}$ gives

\begin{equation}
\begin{aligned}
n_{c} &= \mathcal{L}\!\left(c;\left\{c_{m^{\ast}\!,q}\right\},
                              \left\{n_{c,m^{\ast}\!,q}\right\}\right),\\
H     &= \mathcal{L}\!\left(c;\left\{c_{m^{\ast}\!,q}\right\},
                              \left\{H_{m^{\ast}\!,q}\right\}\right),
\end{aligned}
\label{eq:oct-interp}
\end{equation}

\noindent where $\mathcal{L}$ denotes piecewise linear
interpolation. The $c$ knots alternate in direction between adjacent
octants, which keeps $n_{c}$ and $H$ continuous across every boundary.
Calibrated values are reported in Section~\ref{sec:Results}.

Each tendon is a Nitinol wire of diameter $D_{t}=0.16~\mathrm{mm}$, nominal elastic modulus $E_{t}=79~\mathrm{GPa}$ and routing length $L_{t,j}$ ($L_{t,1}=L_{t,4}=210~\mathrm{mm}$, $L_{t,2}=L_{t,3}=230~\mathrm{mm}$), with effective axial stiffness $k_{j}=E_{t}A/L_{t,j}$ and $A=\pi D_{t}^{2}/4$. \mycomment{The superelastic response is not strictly linear, and any systematic error in $k_{j}$ is absorbed by the calibrated $n_{c}$.} Tendon tension alone holds the disks in contact. The tendons are assembled under pretension $F_{0}$, and each pair is actuated antagonistically with both tendons remaining in tension,

\begin{equation}
F_{j} = F_{0} - k_{j}\,\Delta l_{j},
\qquad j = 1,\dots,4.
\label{eq:mech-force}
\end{equation}

\noindent Both tendons of a pair act at radius $r$ in
opposing senses, the pretension cancelling. Tendons 1 and 3 generate a
moment about $Y_{\mathrm{m}}$, and tendons 2 and 4 about $X_{\mathrm{m}}$,

\begin{equation}
M_{y} = (F_{1}-F_{3})\, r,\;\;
M_{x} = (F_{2}-F_{4})\, r,\;\;
M' = \sqrt{M_{x}^{2}+M_{y}^{2}},
\label{eq:mech-moments}
\end{equation}

\noindent of which the resultant $M'$ enters the
correction. Since $F_{0}$ cancels, it was not measured.

Following~\cite{qi2023telerobotic}, the section is treated as elements acting in parallel, reaching equilibrium at the stiffness-weighted mean curvature
$K_{f}=\sum_{i}EI_{i}K_{i}/\sum_{i}EI_{i}$. Two elements are retained, the disk stack and the tendon actuation. The disk stack, of effective stiffness $EI/n_{c}$, resists bending, while the tendons, of secant stiffness $M'/K_{f}$, bend it toward $K_{g}$,

\begin{equation}
K_{f} =
\frac{(M'/K_f)K_g}
     {(EI/n_c)+ (M'/K_f)}.
\label{eq:mech-implicit}
\end{equation}

\noindent Solving Eq.~\eqref{eq:mech-implicit} gives the
non-negative root

\begin{equation}
K_{f} = \frac{-K_{a} + \sqrt{K_{a}^{2} + 4\,K_{a}K_{g}}}{2},
\qquad K_{a} = \frac{n_{c}M'}{EI}.
\label{eq:mech-Kf}
\end{equation}

\noindent Hence $E_{t}$, $A$, $L_{t,j}$ and $EI$ enter through the actuation curvature $K_{a}$. Eq.~\eqref{eq:mech-force} attributes the full stroke to tension change and overestimates $M'$ at large strokes, where most of the stroke bends the joint rather than elongating the tendon. This error, the superelastic nonlinearity of Nitinol and the uncertainty in $EI$ are therefore absorbed by the direction-indexed gain $n_{c}$, and the semi-empirical CFK model uses nominal $E_{t}$ and $EI$. The curvature deficit is returned to the commanded strokes through a single scale factor,

\begin{equation}
\Delta l_{i,\mathrm{comp}} = \sigma\,\Delta l_{i,\mathrm{geo}},
\qquad \sigma = \frac{K_{f}}{K_{g}}, \qquad i = 1,2,
\label{eq:mech-sigma}
\end{equation}

\noindent where $\Delta l_{i,\mathrm{geo}}$ and $\Delta l_{i,\mathrm{comp}}$ are the geometric and compliance-corrected strokes, and $\sigma$ is set to zero when both strokes are zero. Since Eq.~\eqref{eq:fk-zeta} is nonlinear in the stroke, scaling the strokes by $\sigma$ scales the attained curvature approximately. Since $\sigma$ leaves the coupling ratio unchanged, the correction acts weakly on the bending plane, changing it by less than $2^{\circ}$ in the configurations tested here.

Let $\Delta l=[\Delta l_{1},\Delta l_{2}]^{\!\top}$. The
bend magnitude is evaluated on the backlash-shifted strokes
$\Delta l^{\mathrm{e}}=\mathcal{B}(\Delta l)$ and the bending plane on the
unshifted strokes. The shift alters the stroke ratio,
and the two evaluations are reconciled by a rotation about $Z$,

\begin{equation}
\Delta\phi_{1} = \Phi\!\left(\sigma\,\Delta l\right)
               - \Phi\!\left(\sigma\,\Delta l^{\mathrm{e}}\right),
\quad
T = R_{z}\!\left(\Delta\phi_{1}\right)
    T_{\mathrm{final}}\!\left(\sigma\,\Delta l^{\mathrm{e}}\right),
\label{eq:mech-reconcile}
\end{equation}

\noindent where $\Phi(\cdot)$ denotes the bending plane
of Eq.~\eqref{eq:fk-pose}. Eq.~\eqref{eq:mech-reconcile} defines the
predicted pose.

\subsection{Modified Prandtl--Ishlinskii (MPI) Model Development}
\label{sec:mpi}

The bending plane predicted by the GFK and CFK models agrees closely with the measured plane once the strokes are established (Section~\ref{sec:Results}), whereas $\theta$ does not. The measured response separates into increasing and decreasing branches, saturates near maximum bend, and has a branch separation that varies with stroke. A classical Prandtl--Ishlinskii (PI) formulation superposes play operators on a linear backbone, which yields point-symmetric loops that cannot saturate, unlike the measured response. Therefore, we adopt a modified form that retains the PI structure of a backbone and a loop-generating term. The linear backbone is replaced by a saturating envelope, as in the generalized PI model~\cite{aljanaideh2009generalized}, and the branch separation is identified directly from the measurement rather than by superposing play operators. The MPI model is therefore of PI type in its backbone--loop decomposition rather than an operator-based PI model, which is sufficient for the rest-to-target motions considered in this work.

Let $u$ denote the larger-magnitude tendon stroke. The
recorded sweep is split into cycles at the extrema of the smoothed stroke record, and the segments are resampled onto a common grid and averaged, giving mean branches $\theta_{\mathrm{inc}}(u)$ and $\theta_{\mathrm{dec}}(u)$ whose mean is the hysteresis-free backbone. A sigmoid is fitted to the backbone by nonlinear least squares,

\begin{equation}
f(u) =
\frac{a_1}{1 + e^{-a_2(u-a_3)}} + a_4,
\label{eq:mpi-envelope}
\end{equation}

\noindent where $a_{1}$ is the separation of the asymptotes,
$a_{2}$ the steepness, $a_{3}$ the stroke at the inflection point and $a_{4}$ the lower asymptote, the asymptotes generally lying outside the stroke range, reproducing both the near-linear response about rest and the saturation near maximum bend. The branch separation is taken as the measured gap between the mean branches,

\begin{equation}
g(u) = \mathcal{S}\!\left[\max\!\left(
\theta_{\mathrm{dec}}(u)-\theta_{\mathrm{inc}}(u),\,0\right)\right],
\label{eq:mpi-gap}
\end{equation}

\noindent where $\mathcal{S}[\cdot]$ denotes
Savitzky--Golay smoothing~\cite{KENNEDY2020102743}
(cubic, window of one sixth of the grid), which suppresses noise without flattening the loop width near maximum bend. The predicted branches follow as the envelope of Eq.~\eqref{eq:mpi-envelope} opened symmetrically by the
gap of Eq.~\eqref{eq:mpi-gap},

\begin{equation}
\hat{\theta}_{\mathrm{inc}}(u) = f(u) - \tfrac{1}{2}g(u),
\qquad
\hat{\theta}_{\mathrm{dec}}(u) = f(u) + \tfrac{1}{2}g(u).
\label{eq:mpi-branches}
\end{equation}

The model describes the major loop under monotonic loading from rest and does not represent minor loops, so the inverse of Section~\ref{sec:ik-mpi} is applied to targets approached from rest.

\subsection{Compliance-corrected Inverse Kinematic (CIK) Model}
\label{sec:ik}

The CIK model computes the strokes required for a target bending angle $\theta^{\ast}$ and bending plane $\phi_{1}^{\ast}$, with the prismatic extension fixed. The geometric inverse alone is insufficient, since compliance and backlash reduce the attained bend in a direction-dependent way, and the model therefore inverts the full pipeline of Sections~\ref{sec:fk}--\ref{sec:mechanics}. The GFK model applied to $\Delta l$ gives the uncorrected plane, which with the coupling ratio indexes the lookup of Eq.~\eqref{eq:oct-interp} for $n_{c}$ and $H$. Applying $H$ through Eq.~\eqref{eq:hyst-map} gives $\Delta l^{\mathrm{e}}$, from which Eqs.~\eqref{eq:mech-force}--\eqref{eq:mech-sigma} return $\sigma$, and the two angles follow as

\begin{equation}
\theta = \Theta\!\left(\sigma\,\Delta l^{\mathrm{e}}\right),
\qquad
\phi_{1} = \Phi\!\left(\sigma\,\Delta l\right),
\label{eq:ik-branches}
\end{equation}

\noindent where $\Theta(\cdot)$ and $\Phi(\cdot)$ evaluate $\theta$ and $\phi_1$ through Eq.~\eqref{eq:fk-pose}. With two targets and two unknowns the problem is square,

\begin{equation}
e\!\left(\Delta l\right) =
\left[\theta-\theta^{\ast},\
\Psi\!\left(\phi_{1}-\phi_{1}^{\ast}\right)\right]^{\!\top}
= 0,
\label{eq:ik-residual}
\end{equation}

\noindent where $\Psi(\cdot)$ maps its argument into $(-\pi,\pi]$,
keeping the residual continuous across the $0/2\pi$ boundary. Eq.~\eqref{eq:ik-residual} is solved by the Levenberg--Marquardt method~\cite{sugihara2011solvability} (tolerance $10^{-8}$) with a finite-difference Jacobian, the damping term bounding the step where the local linear model is unreliable across an octant boundary. The iteration is seeded from a linear approximation of the geometry,

\begin{equation}
\Delta l_{1}^{(0)} = -\mu\cos\phi_{1,\mathrm{m}}^{\ast},
\qquad
\Delta l_{2}^{(0)} = -\mu\sin\phi_{1,\mathrm{m}}^{\ast},
\label{eq:ik-init}
\end{equation}

\noindent with $\mu$ scaling linearly with $\theta^{\ast}$, the negative
sign reflecting that a retracted tendon bends the joint toward itself.
The seed is clipped to the admissible stroke range, and
a converged solution outside that range is flagged.

\subsection{MPI Inverse Kinematic (MPIIK) Model}
\label{sec:ik-mpi}


For a valid target, the MPIIK model computes the larger-magnitude stroke $\Delta l_{\mathrm{L}}$, while the CIK model determines the smaller stroke $\Delta l_{\mathrm{S}}$. The model of Section~\ref{sec:mpi} is identified at each experimental direction, giving a bank of loops. Each entry $b$ records the direction $\phi_{1}^{(b)}$, the branches of
Eq.~\eqref{eq:mpi-branches}, and the scaling quantities $u_{0}^{(b)}$, $u_{\mathrm{pk}}^{(b)}$, $\theta_{0}^{(b)}$ and $\theta_{\mathrm{pk}}^{(b)}$, the stroke and $\theta$ at rest and at the turning point (peak) of the loop, the rest angle being extrapolated from the increasing branch. Since loops at different directions differ in stroke range and angular reach, each is normalized,

\begin{equation}
\bar{u}^{(b)} = \frac{u-u_{0}^{(b)}}
                     {u_{\mathrm{pk}}^{(b)}-u_{0}^{(b)}},
\qquad
\bar{\theta}^{(b)} = \frac{\theta-\theta_{0}^{(b)}}
                          {\theta_{\mathrm{pk}}^{(b)}-\theta_{0}^{(b)}},
\label{eq:ikmpi-norm}
\end{equation}

\noindent so that every loop runs from $(0,0)$ at rest to $(1,1)$ at its turning point, irrespective of stroke sign. For a query direction $\phi_{1}^{\ast}$, the nearest bank directions above and below are found circularly, at angular distances $\delta_{\rm hi}$ and
$\delta_{\rm lo}$, and weighted by inverse distance,

\begin{equation}
\omega_{\rm lo} = \frac{\delta_{\rm hi}}{\delta_{\rm lo}+\delta_{\rm hi}},
\qquad
\omega_{\rm hi} = \frac{\delta_{\rm lo}}{\delta_{\rm lo}+\delta_{\rm hi}}.
\label{eq:ikmpi-weights}
\end{equation}

\noindent The four scaling quantities are blended with
these weights, and quantities without the superscript $(b)$ denote blended values. Blending the normalized branches of Eq.~\eqref{eq:ikmpi-norm} and inverting the normalization with the blended scalings gives the loop at the query direction,

\begin{equation}
\hat{\theta}_{j}(u) = \theta_{0} + \left(\theta_{\mathrm{pk}}-\theta_{0}\right)
\left[\omega_{\rm lo}\bar{\theta}_{j}^{(\rm lo)}(\bar{u})
     + \omega_{\rm hi}\bar{\theta}_{j}^{(\rm hi)}(\bar{u})\right],
\label{eq:ikmpi-blend}
\end{equation}

\noindent where $j\in\{\mathrm{inc},\mathrm{dec}\}$ denotes
the branch and $\bar{u}$ follows from Eq.~\eqref{eq:ikmpi-norm} with the
blended $u_{0}$ and $u_{\mathrm{pk}}$.

In the CIK experiments with the catheter, directional interpolation alone
reproduced the measured loop shape but predicted a slightly larger $\theta$ than was measured. A loop coefficient $\lambda$ therefore scales the blended loop of Eq.~\eqref{eq:ikmpi-blend}, both branches and the peak, about the rest angle, $\hat{\theta}_{j} \leftarrow \theta_{0} + \lambda(\hat{\theta}_{j}-\theta_{0})$. Two observations from these experiments define $\lambda$. The required value of $\lambda$ increased with the commanded depth relative to the blended peak, $d^{\ast}=\theta^{\ast}/\theta_{\mathrm{pk}}$, whereas the hysteresis gap of the bracketing loops varied negligibly and reduces to a constant offset. Depth is therefore retained as the single predictor,

\begin{equation}
\lambda = \min\!\left(\max\!\left(\lambda_{0} + \lambda_{1}\,d^{\ast},\
          \lambda_{\min}\right),\ \lambda_{\max}\right).
\label{eq:ikmpi-coeff}
\end{equation}

\noindent For each CIK experiment with the catheter, the value of $\lambda$ that reduced the model peak to the desired peak was identified by intersecting the stroke with the desired peak.  A linear relation in depth was fitted to these values as a starting point, and $\lambda_{0}$ and $\lambda_{1}$ were then adjusted manually until the model peaks matched the desired peaks of the CIK experiments. The MPIIK and TIK data were not used. The identified constants are reported in Section~\ref{sec:Results}.

A target is reachable if $\theta^{\ast}\le\theta_{\mathrm{pk}}$ after contraction. The required stroke follows by inverting the increasing branch of Eq.~\eqref{eq:ikmpi-blend}, $u^{\ast}=(\hat{\theta}_{\mathrm{inc}})^{-1}(\theta^{\ast})$, which is single-valued since the branch is monotone across the bank, and is used because the target is approached from rest. The CIK solution at the same target provides the coupling ratio and the stroke signs, and imposing the MPI magnitude gives

\begin{equation}
\left|\Delta l_{\mathrm{L}}\right| = \left|u^{\ast}\right|,
\qquad
\left|\Delta l_{\mathrm{S}}\right| = c\left|u^{\ast}\right|,
\label{eq:ikmpi-combine}
\end{equation}

\noindent the plane thus being set by the CIK model and
the bending angle by the identified model.

\subsection{Task-Space Inverse Kinematic (TIK) Model}
\label{sec:ik-task}

First, the TIK model resolves a target catheter tip position in the experimental frame into the $\theta$, $\phi_{1}$ and $p$ that reach it, which are passed to the MPIIK model. The catheter distal tip to the bending joint tip is modeled as straight and rigid, so the tip position depends on the two strokes and the prismatic extension, giving three unknowns against three position components,

\begin{equation}
x^{\ast} = \arg\min_{x \in \Omega}
  \left\|P(x) - P^{\ast}\right\|_{2}^{2},
\label{eq:ikt-residual}
\end{equation}

\noindent where $x=[\Delta l_{1},\Delta l_{2},p]^{\!\top}$,
$\Omega = \{x \mid x_{\min} \le x \le x_{\max}\}$ is the admissible set defined by the actuator limits, and $P(x)$ is the tip position from Eq.~\eqref{eq:mech-reconcile}. The strokes are used as decision variables because the alternating rotations do not commute, so the angles do not parameterize the mechanism independently. For a fixed bending pose, the extension acts along the tip tangent and its optimum follows by
projection,

\begin{equation}
p^{\ast} = \min\!\left(\max\!\left(
  \hat{z}_{\mathrm{bend}}^{\!\top}\left(P^{\ast}-P_{\mathrm{bend}}\right),\
  p_{\min}\right),\ p_{\max}\right),
\label{eq:ikt-h}
\end{equation}

\noindent which reduces the seed search to the two
strokes. As the residual is not convex, candidates are placed along the target heading over a grid of magnitudes, with small heading perturbations, and each is scored by its residual with $p$ from Eq.~\eqref{eq:ikt-h}. The best is refined on all three variables by bound-constrained nonlinear least squares. Since a target may be reached by a deeper bend with less insertion or the reverse, the lowest-residual seed is retained. The angles are recovered by evaluating Eq.~\eqref{eq:ik-branches} at the converged strokes, giving the target pose $(\theta^{\ast},\phi_{1}^{\ast},p^{\ast})$. The extension is commanded directly and the angles are passed to the MPIIK model, the geometric pipeline setting direction and reach while its stroke-to-angle map is superseded by the measured one.
\begin{figure}[t]
    \centering
    \vspace{-4 pt}
    \includegraphics[width=0.95\linewidth]{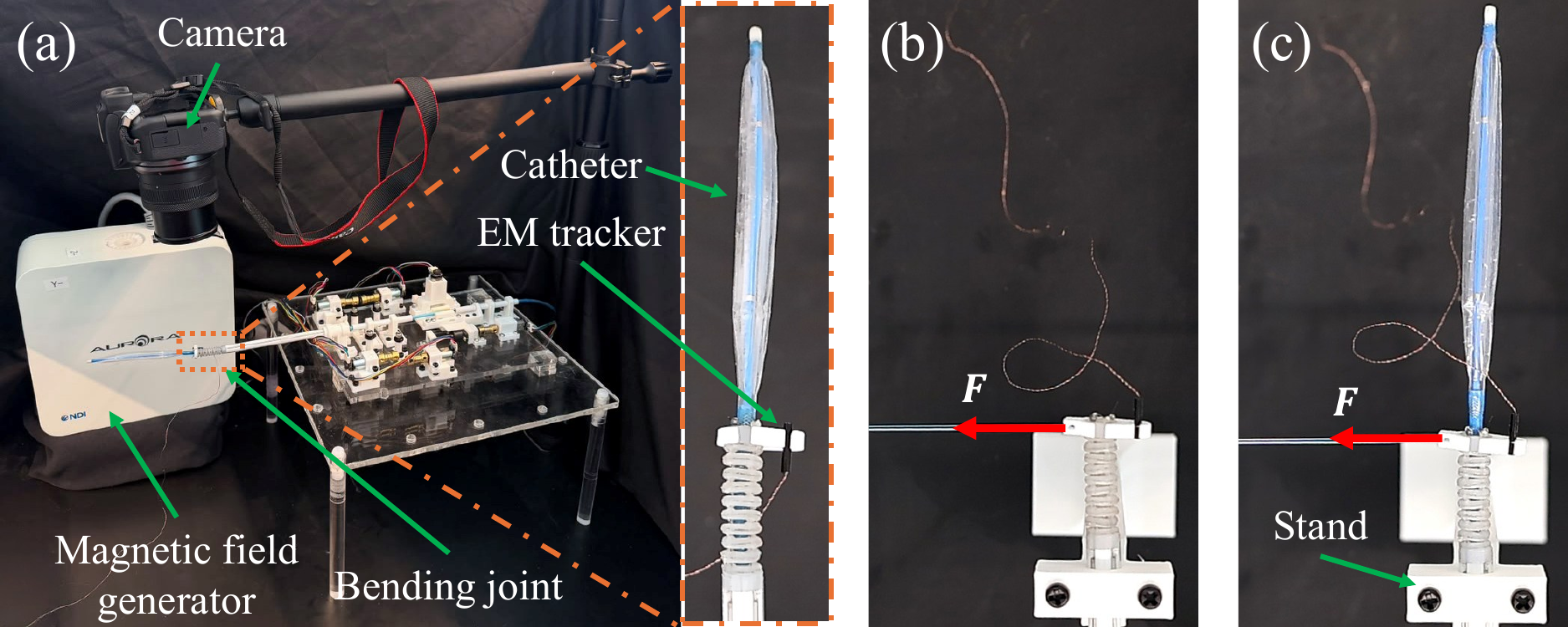}
    \vspace{-6 pt}
    \caption{Experimental setups, (a) kinematics experiments with the catheter, (b) bending stiffness identification without the catheter, and (c) bending stiffness identification with the catheter, where $F$ is the applied lateral force.}
    \vspace{-8 pt}
    \label{fig:experiment_setup}
\end{figure}

\begin{figure}[t]
    \centering
    \includegraphics[width=0.95\linewidth]{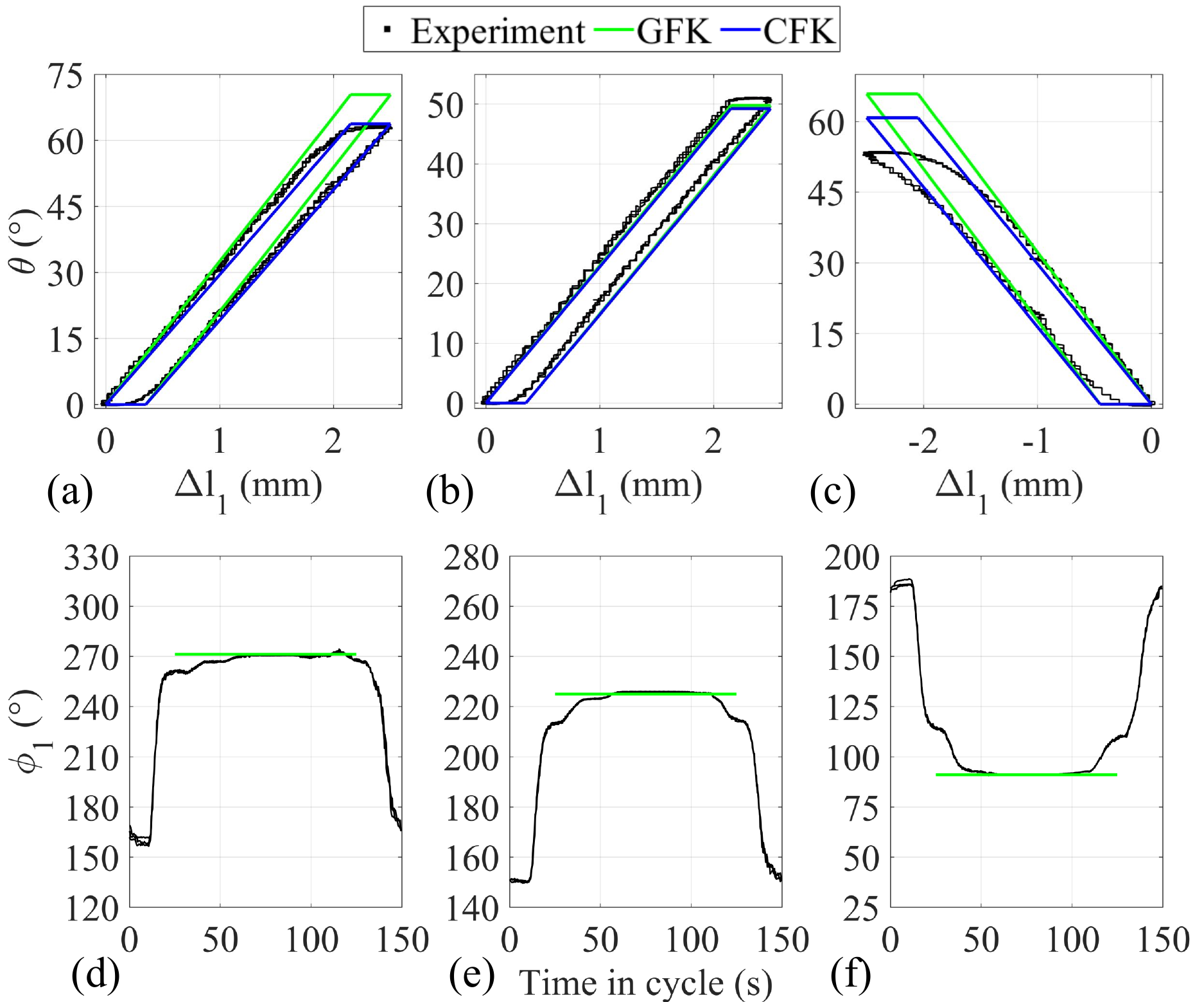}
    \vspace{-6 pt}
    \caption{FK experiments without the catheter, (a)--(c) bending angle ($\theta$) against tendon stroke and (d)--(f) bending plane ($\phi_{1}$) over actuation cycles in FK-NC1 $(\Delta l_{1},\Delta l_{2})=(2.5,~2.5)$~mm, FK-NC2 $(2.5,~0)$~mm and FK-NC3 $(-2.5,~-2.5)$~mm, respectively.}
    \vspace{-8 pt}
    \label{fig:FKNC-combined}
\end{figure}
\section{Results}
\label{sec:Results}
\subsection{Experimental Setup and Stiffness Identification}
\label{sec:experiment}

\begin{figure}[t]
    \centering
    \vspace{-4 pt}
    \includegraphics[width=0.95\linewidth]{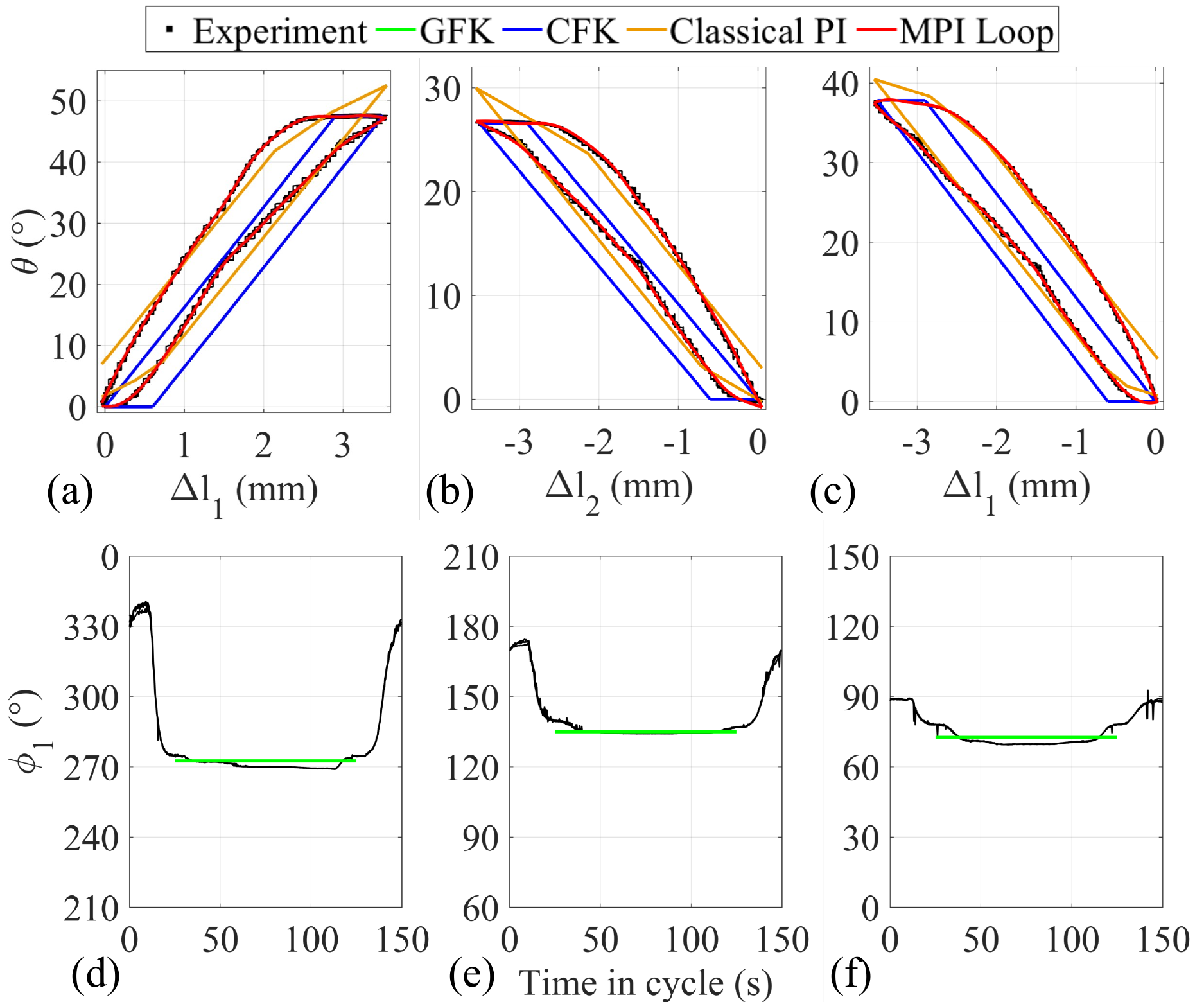}
    \vspace{-6 pt}
    \caption{FK experiments with the catheter, (a)--(c) bending angle ($\theta$) against tendon stroke and (d)--(f) bending plane ($\phi_{1}$) over actuation cycles in FK-C1 $(\Delta l_{1},\Delta l_{2})=(3.5,~3.5)$~mm, FK-C2 $(0,~-3.5)$~mm and FK-C3 $(-3.5,~-1.75)$~mm, respectively.}
    \vspace{-8 pt}
    \label{fig:FKC-combined}
\end{figure}

\begin{figure}[t]
    \centering
    \vspace{-4 pt}
    \includegraphics[width=0.95\linewidth]{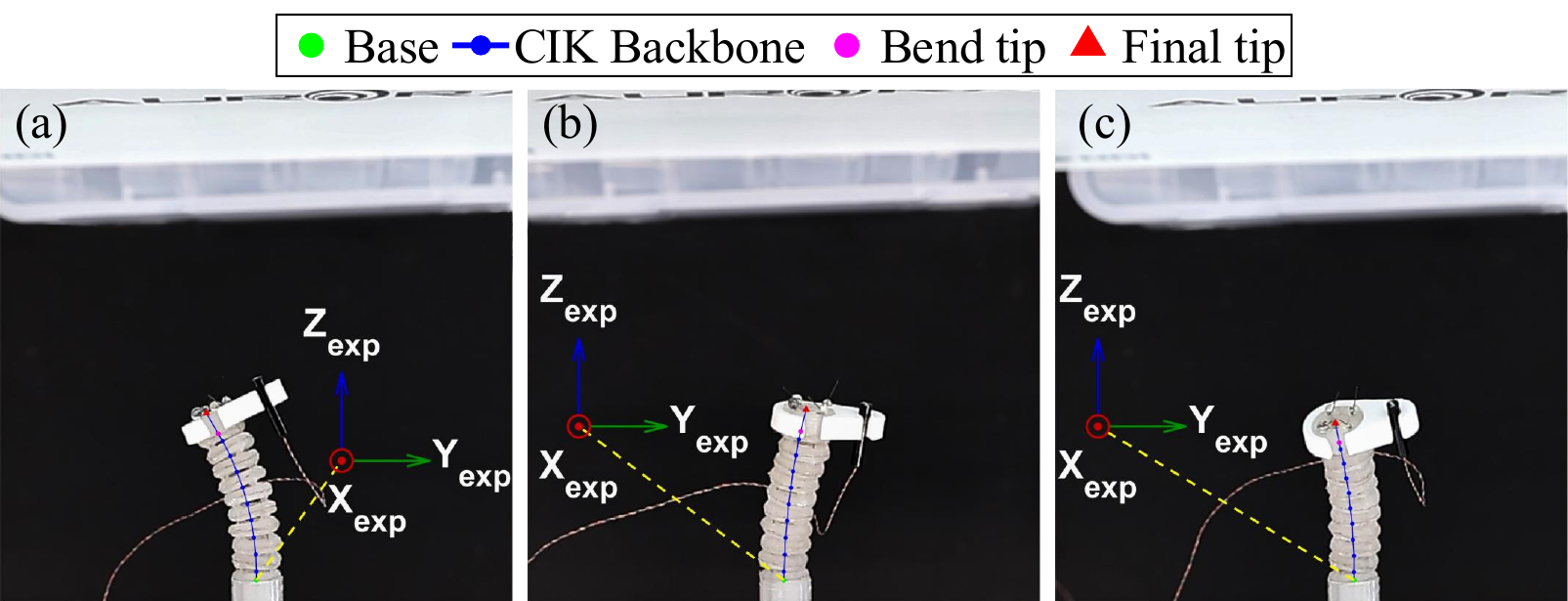}
    \vspace{-6 pt}
    \caption{Robot at peak bend with the CIK backbone in the CIK experiments without the catheter, (a) CIK-NC1 $(\phi_{1}=282.46^{\circ},\ \theta=30.53^{\circ})$, (b) CIK-NC2 $(\phi_{1}=22.27^{\circ},\ \theta=23.82^{\circ})$, and (c) CIK-NC3 $(\phi_{1}=347.59^{\circ},\ \theta=30.29^{\circ})$.}
    \vspace{-8 pt}

        \label{fig:CIKNC-bend}

    \vspace{16 pt}
    \includegraphics[width=0.95\linewidth]{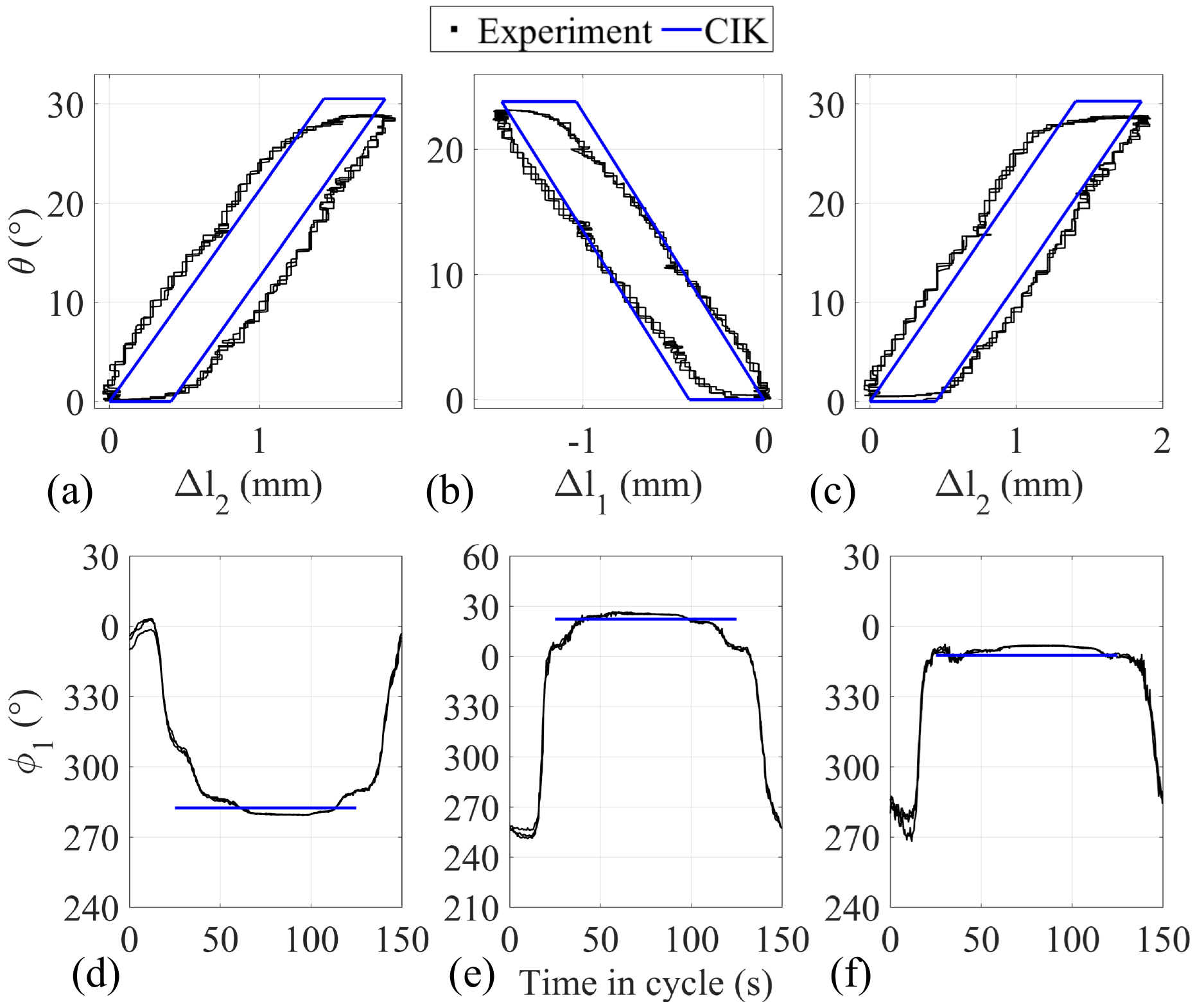}
    \vspace{-6 pt}
    \caption{CIK experiments without the catheter, (a)--(c) bending angle ($\theta$) against the larger-magnitude tendon stroke and (d)--(f) bending plane ($\phi_{1}$) over actuation cycles in CIK-NC1, CIK-NC2 and CIK-NC3, respectively.}
    \vspace{-8 pt}
    \label{fig:CIKNC-combined}
\end{figure}

 Pose measurements were obtained using a 6-DOF electromagnetic (EM) tracking system (Aurora, Northern Digital Inc., Canada). The kinematic experiments used the setup shown in Fig.~\ref{fig:experiment_setup}(a), and their results are presented in Figs.~\ref{fig:FKNC-combined}--\ref{fig:MPIIK-combined}. $\theta$ was obtained from the orientation of the EM sensor at the tip-side joint holder, and $\phi_{1}$ from the projection of its position onto the base $XY$ plane. The maximum strokes were selected to obtain a significant bend while limiting saturation, which some directions without the catheter still reached.

The bending stiffness $EI$ required by the compliance-corrected models was identified from cantilever tests with and without the catheter (Figs.~\ref{fig:experiment_setup}(b) and (c)). With a 3D-printed stand supporting the joint holder, a string attached to the tip holder was routed over a pulley to a hanging mass, applying horizontal forces $F$ of $0.315~\mathrm{N}$ and $0.591~\mathrm{N}$ at the tip as separate load cases. The tip deflection $\delta$ along the load direction was measured with the EM tracker, from the settled unloaded position to the end of the loaded hold. $EI$ was obtained for each load from the Euler--Bernoulli cantilever relation,

\begin{equation}
EI = \frac{FL^{3}}{3\delta}
\label{eq:flexural_rigidity}
\end{equation}

\noindent and the two values were averaged. Since the joint is a stack of pivoting disks rather than a uniform beam, this value is an effective rigidity that enters the model through $K_{a}$ in Eq.~\eqref{eq:mech-Kf}.

The length from the joint base to the loading point is $L=25~\mathrm{mm}$, which exceeds the bending joint length by $2.5~\mathrm{mm}$ $(p=2.5~\mathrm{mm})$. The tip deflections were $0.61$ and $1.01~\mathrm{mm}$ without the catheter, giving $EI=2689.55$ and $3047.65~\mathrm{N\,mm^{2}}$. With the catheter the deflections were $0.47$ and $0.92~\mathrm{mm}$, giving $3490.69$ and $3345.79~\mathrm{N\,mm^{2}}$. The averaged values of $2868.60$ and $3418.24~\mathrm{N\,mm^{2}}$ were used in the models. The catheter increases the rigidity by about $19\%$, as the catheter and joint act in parallel in bending.

\vspace{-0.2 cm}
\subsection{Forward Kinematics and Model Identification}
\label{fk:experiment}

Eighteen forward kinematic (FK) experiments were carried out across the modified octants of the disk face in the without-catheter configuration, and an additional eighteen in the with-catheter configuration.
These experiments populated the octant lookup used by the CFK and CIK models in each configuration, and the MPI loop bank of Section~\ref{sec:ik-mpi} was identified from the with-catheter configuration experiments. Apart from the leave-one-out tests, the errors reported in this sub-section are therefore identification fits, and prediction is assessed on the held-out targets of Sections~\ref{ik:experiment} and~\ref{task:experiment}. Tendon strokes were commanded as sinusoidal inputs with a $150~\mathrm{s}$ period over four cycles, in all forward and inverse kinematics experiments. In all experiments, $\phi_{1}$ is reported in the experimental frame. $\theta$ is identical in both
frames. In all experiments, we compute the root mean square error (RMSE) and mean absolute error (MAE) of $\phi_{1}$ over the middle two-thirds of each cycle, and we report the settled value as the offset from the commanded plane at the midpoint of the cycles. Near rest both strokes approach zero and their ratio becomes ill-conditioned, so the measured plane is not meaningful there. Across the actuation cycles of each experiment, the peak $\theta$ varied by less than $0.6^\circ$ and the settled $\phi_1$ by less than $0.7^\circ$, and its standard deviation at the same time in the cycle averaged below $0.5^{\circ}$, indicating a repeatable response.

\begin{table*}[!t]
\renewcommand{\arraystretch}{1.05}
\setlength{\tabcolsep}{3.5pt}
\caption{Modified Octant Lookup and MPI Loop Bank Without and With the Catheter}
\label{tab:oct}
\centering
\footnotesize
\begin{tabular}{|c|r|r|c|r|c|r|r|c|r|r|r|r|r|}
\hline
 & & & & \multicolumn{3}{c|}{Without catheter}
       & \multicolumn{7}{c|}{With catheter} \\
 & & & & \multicolumn{3}{c|}{($L_{\max}=2.5$~mm)}
       & \multicolumn{7}{c|}{($L_{\max}=3.5$~mm)} \\
\cline{5-14}
Octant & \multicolumn{1}{c|}{$\Delta l_{1}/L_{\max}$}
       & \multicolumn{1}{c|}{$\Delta l_{2}/L_{\max}$} & $c$
       & \multicolumn{1}{c|}{$\phi_{1,\mathrm{exp}}$} & $H$
       & \multicolumn{1}{c|}{$n_{c}$}
       & \multicolumn{1}{c|}{$\phi_{1,\mathrm{exp}}$} & $H$
       & \multicolumn{1}{c|}{$n_{c}$}
       & \multicolumn{1}{c|}{$a_{1}$} & \multicolumn{1}{c|}{$a_{2}$}
       & \multicolumn{1}{c|}{$a_{3}$} & \multicolumn{1}{c|}{$a_{4}$} \\
 & & & & \multicolumn{1}{c|}{(deg)} & (mm) &
       & \multicolumn{1}{c|}{(deg)} & (mm) &
       & \multicolumn{1}{c|}{(deg)} & \multicolumn{1}{c|}{(mm$^{-1}$)}
       & \multicolumn{1}{c|}{(mm)} & \multicolumn{1}{c|}{(deg)} \\
\hline
8\,/\,1  & $-$1.00 & 1.00 & 1.00 & $-$1.80 & 0.450 & 21.24 & $-$3.27 & 0.500 & 1.44 & 64.2 & 1.21 & 0.90 & $-$16.3 \\
1        & $-$1.00 & 0.50 & 0.50 & 17.57 & 0.425 & 257.88 & 16.92 & 0.550 & 1.77 & 55.2 & $-$1.11 & $-$1.11 & $-$12.5 \\
1\,/\,2  & $-$1.00 & 0.00 & 0.00 & 45.00 & 0.350 & 158.20 & 45.00 & 0.500 & 1.74 & 58.2 & $-$1.11 & $-$0.73 & $-$18.0 \\
2        & $-$1.00 & $-$0.50 & 0.50 & 72.13 & 0.500 & 255.76 & 72.65 & 0.600 & 1.85 & 61.2 & $-$0.95 & $-$0.83 & $-$18.8 \\
2\,/\,3  & $-$1.00 & $-$1.00 & 1.00 & 91.05 & 0.450 & 31.53 & 92.16 & 0.600 & 1.37 & 65.3 & $-$1.16 & $-$0.72 & $-$20.4 \\
3        & $-$0.50 & $-$1.00 & 0.50 & 108.89 & 0.500 & 7.32 & 109.44 & 0.600 & 1.30 & 42.9 & $-$1.25 & $-$0.86 & $-$10.7 \\
3\,/\,4  & 0.00 & $-$1.00 & 0.00 & 135.00 & 0.450 & 2.58 & 135.00 & 0.600 & 0.89 & 38.4 & $-$1.23 & $-$0.92 & $-$10.0 \\
4        & 0.50 & $-$1.00 & 0.50 & 161.33 & 0.600 & 6.66 & 160.87 & 0.600 & 1.83 & 47.9 & $-$1.24 & $-$0.95 & $-$11.2 \\
4\,/\,5  & 1.00 & $-$1.00 & 1.00 & 179.51 & 0.425 & 42.42 & 178.59 & 0.500 & 1.47 & 65.2 & 1.25 & 0.83 & $-$17.1 \\
5        & 1.00 & $-$0.50 & 0.50 & 198.32 & 0.450 & 256.64 & 197.97 & 0.600 & 2.53 & 62.1 & 1.13 & 0.86 & $-$16.8 \\
5\,/\,6  & 1.00 & 0.00 & 0.00 & 225.00 & 0.350 & 228.50 & 225.00 & 0.500 & 2.30 & 56.4 & 1.20 & 0.97 & $-$13.4 \\
6        & 1.00 & 0.50 & 0.50 & 251.98 & 0.400 & 258.06 & 252.45 & 0.600 & 2.47 & 60.3 & 1.11 & 0.96 & $-$15.0 \\
6\,/\,7  & 1.00 & 1.00 & 1.00 & 271.25 & 0.350 & 25.19 & 272.53 & 0.600 & 1.72 & 61.5 & 1.31 & 1.00 & $-$12.1 \\
7        & 0.75 & 1.00 & 0.75 & 279.19 & 0.400 & 12.70 & 280.21 & 0.600 & 1.63 & 52.9 & 1.26 & 0.98 & $-$11.6 \\
7        & 0.50 & 1.00 & 0.50 & 289.26 & 0.425 & 7.02 & 290.00 & 0.600 & 1.47 & 41.2 & 1.40 & 1.13 & $-$6.6 \\
7        & 0.25 & 1.00 & 0.25 & 301.44 & 0.420 & 4.78 & 301.84 & 0.600 & 1.18 & 35.4 & 1.45 & 1.20 & $-$4.9 \\
7\,/\,8  & 0.00 & 1.00 & 0.00 & 315.00 & 0.400 & 1.65 & 315.00 & 0.600 & 0.89 & 33.0 & 1.43 & 1.07 & $-$5.0 \\
8        & $-$0.50 & 1.00 & 0.50 & 340.52 & 0.450 & 6.64 & 339.70 & 0.600 & 1.57 & 43.4 & 1.31 & 1.15 & $-$7.6 \\
8\,/\,1  & $-$1.00 & 1.00 & 1.00 & 358.20 & 0.450 & 21.24 & 356.73 & 0.500 & 1.44 & 64.2 & 1.21 & 0.90 & $-$16.3 \\
\hline
\end{tabular}
\end{table*}
Without the catheter, the joint acts alone, so these experiments assess the GFK model and the compliance correction before the catheter adds its stiffness. Three representative experiments per configuration are presented, covering coupled and single-tendon stroke patterns. All eighteen enter Table~\ref{tab:oct} and the leave-one-out tests of Section~\ref{oct:experiment}. All values below are given in the order of Experiments~FK-NC1--3. The GFK model targeted $\phi_{1}=271.25^{\circ}$, $225^{\circ}$ and $91.05^{\circ}$ with
$\theta=70.38^{\circ}$, $49.77^{\circ}$ and $65.84^{\circ}$. The required
strokes $(\Delta l_{1},\Delta l_{2})$ were $(2.5,\,2.5)$, $(2.5,\,0)$ and
$(-2.5,\,-2.5)$~mm. Both models used the $H$ and $n_{c}$ of Table~\ref{tab:oct}. The $\theta$ RMSE/MAE were $4.49^{\circ}/3.54^{\circ}$,
$2.05^{\circ}/1.53^{\circ}$ and $8.59^{\circ}/6.46^{\circ}$ for the GFK
model, and $1.74^{\circ}/1.13^{\circ}$, $2.29^{\circ}/1.82^{\circ}$ and
$5.48^{\circ}/4.21^{\circ}$ for the CFK model as shown in Figs.~\ref{fig:FKNC-combined}(a)--(c).

In FK-NC1 the GFK model tracks the measurement well below about $20^{\circ}$, whereas the CFK model follows both the trend and the peak. In FK-NC2 the compliance correction is smallest, so the GFK model is the closer of the two, although both fall short of the measured peak by about $1.30^{\circ}$. In FK-NC3, the GFK model follows the trend up to about $30^{\circ}$ and overestimates the peak by $12.34^{\circ}$. In this experiment the measured $\theta$ saturates near the peak. The CFK model was therefore calibrated to follow the trend up to $45^{\circ}$ rather than the saturated peak. The commanded planes were reached in all three experiments as shown in Figs.~\ref{fig:FKNC-combined}(d)--(f). The $\phi_{1}$ RMSE was $4.09^{\circ}$--$7.85^{\circ}$ and the MAE $2.55^{\circ}$--$4.22^{\circ}$. The planes settled $0.75^{\circ}$ below, $0.92^{\circ}$ above and $0.10^{\circ}$ below the target.

The additional stiffness introduced by the catheter causes the measured bending angle to fall below the GFK prediction. The GFK model is therefore not used to describe $\theta$ in this configuration and is retained for $\phi_{1}$.

All values below are given in the order of Experiments FK-C1--3. The target bending planes under the GFK model were $\phi_{1}=272.53^{\circ}$, $135^{\circ}$ and $72.65^{\circ}$, with tendon strokes $(\Delta l_{1},\Delta l_{2})$ of $(3.5,\,3.5)$, $(0,\,-3.5)$ and $(-3.5,\,-1.75)$~mm. The measured peaks were $47.50^{\circ}$, $26.60^{\circ}$ and $37.78^{\circ}$, whereas the GFK model predicted $95.26^{\circ}$, $65.75^{\circ}$ and $70.83^{\circ}$. The identified envelope parameters $(a_{1},a_{2},a_{3},a_{4})$ of Eq.~\eqref{eq:mpi-envelope} are listed in Table~\ref{tab:oct}. In all three cases the measured $\theta$--stroke response is a lens-shaped hysteresis loop with sigmoidal branches as shown in Figs.~\ref{fig:FKC-combined}(a)--(c). 

Against the experiment cycles, the identified MPI loop fits it with RMSE/MAE of $0.55^{\circ}/0.41^{\circ}$, $0.30^{\circ}/0.23^{\circ}$ and $0.40^{\circ}/0.29^{\circ}$. For comparison, a classical PI model \cite{aljanaideh2009generalized}, implemented here as the weighted sum of ten play operators with equally spaced thresholds, was fitted from rest to the same cycle-averaged loops, with nonnegative weights identified by least squares. Against these averaged loops, it gave $\theta$ RMSE/MAE of $2.43^{\circ}/2.08^{\circ}$, $1.44^{\circ}/1.21^{\circ}$ and $1.37^{\circ}/1.13^{\circ}$, against $0.21^{\circ}/0.16^{\circ}$, $0.21^{\circ}/0.17^{\circ}$ and $0.16^{\circ}/0.12^{\circ}$ for the MPI loop. Its linear backbone cannot follow the saturation near the peak, so it exceeds the measured peak by $2.1^{\circ}$--$4.9^{\circ}$, and because its play operators retain memory, it ends $3.4^{\circ}$--$5.2^{\circ}$ above the measured angle after unloading, whereas the joint returns to its straight configuration (Figs.~\ref{fig:FKC-combined}(a)--(c)). \mycomment{The CFK model instead produces a parallelogram-shaped play hysteresis. It was therefore fitted to the peak $\theta$, with $H=0.6~\mathrm{mm}$ and $n_{c}=1.72$, $0.89$ and $1.85$.} In leave-one-out prediction of the eighteen bank loops with $\lambda=1$, interpolating the two bracketing entries gave a mean $\theta$ RMSE/MAE of $3.18^{\circ}/2.84^{\circ}$, against $5.19^{\circ}/4.66^{\circ}$ for the nearest entry, and was more accurate in 16 of the 18 directions. In the same leave-one-out test, the classical PI model gave $3.73^{\circ}/3.14^{\circ}$ and was less accurate than the MPI model in all 18 directions.

The CFK model, calibrated to the measured peak $\theta$ ($H=0.6~\mathrm{mm}$, $n_{c}$ in Table~\ref{tab:oct}), produces a constant-width, parallelogram-shaped loop and cannot follow this lens shape. The commanded planes were reached in all three experiments as shown in Figs.~\ref{fig:FKC-combined}(d)--(f). The $\phi_{1}$ RMSE was $1.40^{\circ}$--$2.85^{\circ}$ and the MAE $0.91^{\circ}$--$2.61^{\circ}$. The planes settled $2.51^{\circ}$, $0.74^{\circ}$, and $2.90^{\circ}$ below the commanded value.

\vspace{-0.2 cm}
\subsection{Modified Octant Lookup and Loop Bank}
\label{oct:experiment}

A modified octant lookup was built for each configuration, with the stroke pattern of every octant listed in columns 2 and 3 of Table~\ref{tab:oct}. The disk circle is partitioned into eight octants of unequal span, with boundaries obtained from the GFK model rather than set at uniform $45^{\circ}$ intervals. Within each octant one tendon stroke is held fixed while the other is varied. The backlash width $H$ of each entry was estimated manually from the horizontal width of the measured $\theta$--stroke loop over its linear range. Three experiments were recorded per octant in both configurations, with five in octant 7. By construction, the octant endpoints are shared, so $n_{c}$ and $H$ are continuous across every boundary, including the wrap from octant 8 to octant 1.

The CFK model produces a constant-width loop, so optimization-based fits over the full measured loop traded off the two branches and did not follow the trend or the peak, and $n_{c}$ was therefore calibrated manually for each direction against an explicit criterion. Without the catheter, the maximum stroke magnitude is $2.5~\mathrm{mm}$, and the criterion is the trend rather than the peak value of $\theta$, since the loop is parallelogram-shaped and saturates near the peak in some directions (Section~\ref{fk:experiment}). Since $n_{c}$ is an effective gain rather than a physical stiffness (Section~\ref{sec:mechanics}), it varies widely across directions. Large values of $n_{c}$ (above 150) occur where the measurement already agrees closely with the GFK model. In that regime the CFK model must reach the GFK peak, which requires the compliance correction to approach unity and therefore $n_{c}$ to be large.
\begin{figure}[t]
    \centering
    \vspace{-4 pt}
    \includegraphics[width=0.95\linewidth]{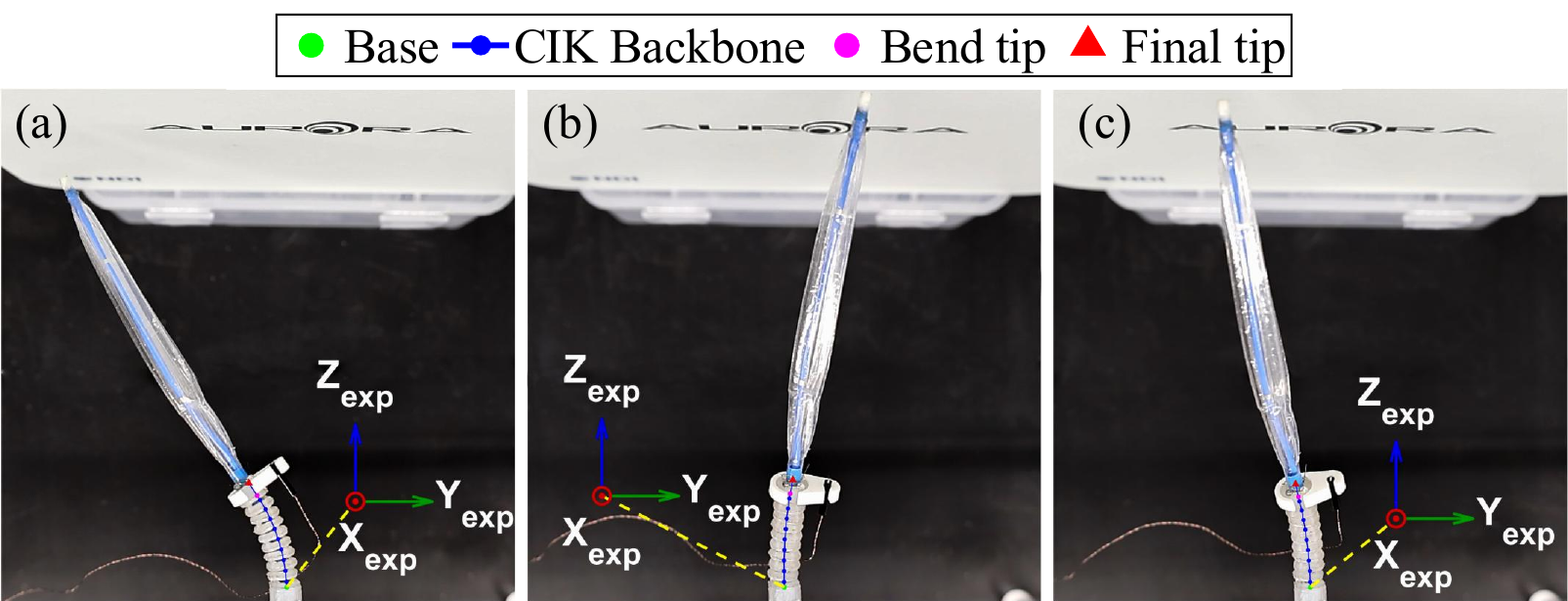}
    \vspace{-6 pt}
    \caption{Robot at peak bend with the CIK backbone in the CIK experiments with the catheter, (a) CIK-C1 $(\phi_{1}=282.46^{\circ},\ \theta=30.61^{\circ})$, (b) CIK-C2 $(\phi_{1}=22.26^{\circ},\ \theta=24.54^{\circ})$, and (c) CIK-C3 $(\phi_{1}=347.61^{\circ},\ \theta=30.17^{\circ})$.}
    \vspace{-8 pt}
     \label{fig:CIKC-bend}

    \vspace{16 pt}
    \includegraphics[width=0.95\linewidth]{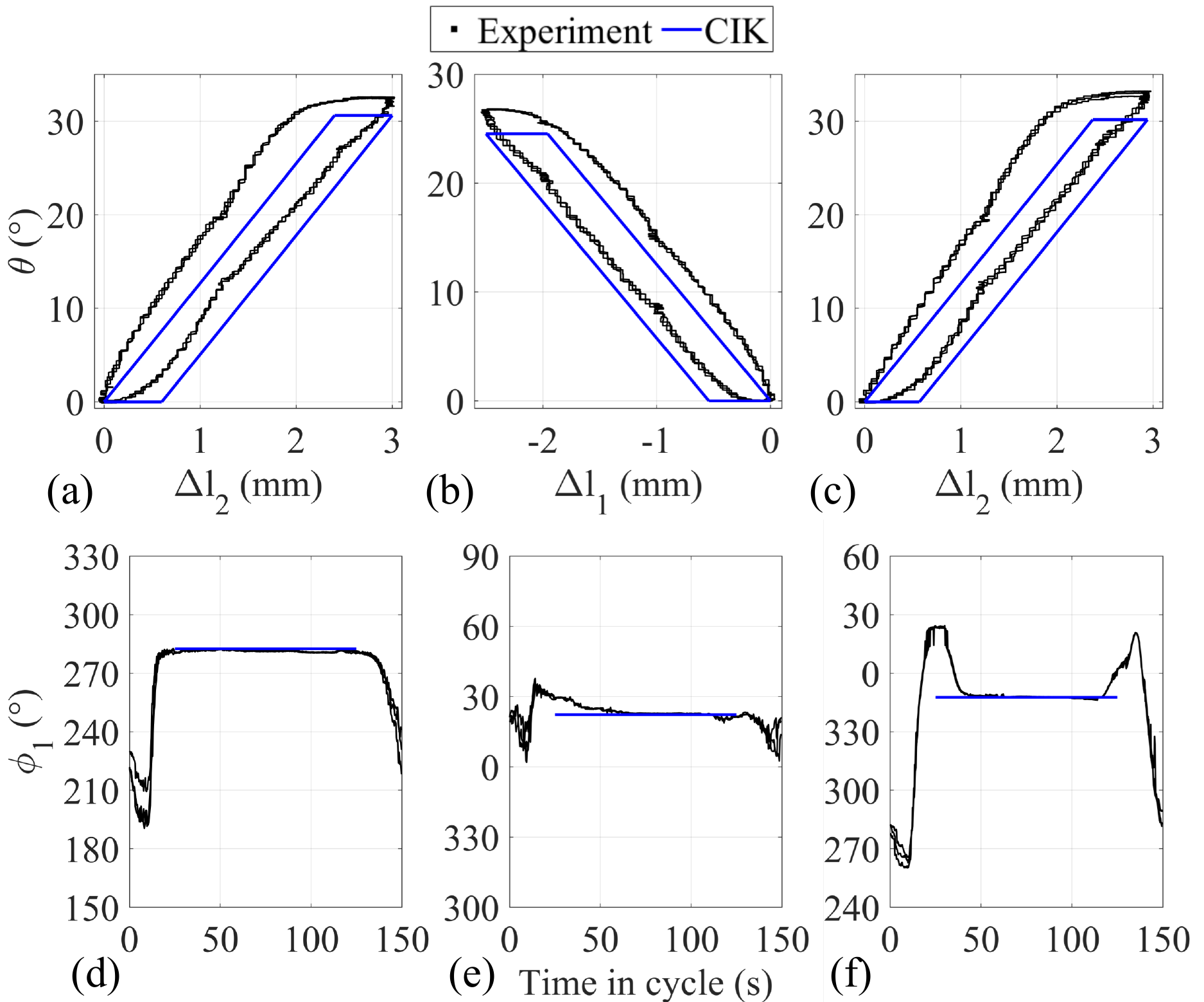}
    \vspace{-6 pt}
   \caption{CIK experiments with the catheter, (a)--(c) bending angle ($\theta$) against the larger-magnitude tendon stroke and (d)--(f) bending plane ($\phi_{1}$) over actuation cycles in CIK-C1, CIK-C2 and CIK-C3, respectively.}
    \vspace{-8 pt}
    \label{fig:CIKC-combined}
\end{figure}
With the catheter, the criterion is the peak value of $\theta$ rather than the trend, since the constant-width CFK loop cannot follow the lens-shaped measured loop (Section~\ref{fk:experiment}). The maximum stroke magnitude is $3.5~\mathrm{mm}$, and $H$ is close to constant across most octants. 

\textcolor{black}{To test the interpolation of Eq.~(14), each of the eighteen calibrated directions was removed in turn and its $n_{c}$ and $H$ were interpolated linearly in $c$ from the two neighboring knots. With the catheter, the predicted loops gave a mean $\theta$ RMSE/MAE of $4.84^{\circ}/4.38^{\circ}$ on both branches, excluding the 5\% of the stroke nearest each turning point, close to the $4.73^{\circ}/4.23^{\circ}$ obtained with each direction's own $n_{c}$ and $H$ and well below the $20.07^{\circ}/15.78^{\circ}$ of the GFK model. Without the catheter, the same three values were $3.20^{\circ}/2.44^{\circ}$, $2.67^{\circ}/2.16^{\circ}$ and $5.25^{\circ}/4.05^{\circ}$ respectively. The interpolated loops had a lower RMSE than the GFK model in all eighteen directions with the catheter and in sixteen without, the two exceptions having large $n_{c}$.}

\newcolumntype{C}[1]{>{\centering\arraybackslash}p{#1}}
\begin{table}[!t]
\renewcommand{\arraystretch}{1.05}
\setlength{\tabcolsep}{4pt}
\caption{CIK and MPIIK Experiments on Common Targets}
\label{tab:cik-mpiik}
\centering
\footnotesize
\begin{tabular}{|c|l|C{0.8cm}|C{0.8cm}|C{0.8cm}|C{0.8cm}|}
\hline
\multirow{2}{*}{Target} & \multicolumn{1}{c|}{\multirow{2}{*}{Error Metric}}
  & \multicolumn{2}{c|}{$\theta~(^\circ)$}
  & \multicolumn{2}{c|}{$\phi_{1}~(^\circ)$} \\
\cline{3-6}
 & & CIK & MPIIK & CIK & MPIIK \\
\hline
\multirow{3}{*}{C1} & RMSE & 3.96 & 3.09 & 1.26 & 1.79 \\
 & MAE & 3.58 & 2.39 & 1.17 & 1.70 \\
  & Peak $\theta$ / settled $\phi_1$ diff. & 1.89 & $-$0.81 & $-$1.11 & 1.79 \\
\hline
\multirow{3}{*}{C2} & RMSE & 2.55 & 3.59 & 2.66 & 1.90 \\
 & MAE & 2.29 & 2.76 & 1.74 & 1.80 \\
 & Peak $\theta$ / settled $\phi_1$ diff. & 2.19 & 0.46 & 0.36 & 1.89 \\
\hline
\multirow{3}{*}{C3} & RMSE & 3.91 & 3.13 & 10.05 & 2.25 \\
 & MAE & 3.50 & 2.34 & 4.20 & 1.35 \\
  & Peak $\theta$ / settled $\phi_1$ diff. & 2.83 & $-$0.27 & 0.38 & 0.54 \\
\hline
\end{tabular}
\end{table}

\subsection{Open-Loop Inverse Kinematics Validation}
\label{ik:experiment}

Three inverse kinematic experiments were carried out in the without-catheter configuration to validate the CIK model (CIK-NC1--3). The commanded strokes returned by the model were applied in open loop. Each experiment targeted a different octant. The desired poses were $(\phi_{1},\theta)=(282.46^{\circ},\,30.53^{\circ})$,
$(22.27^{\circ},\,23.82^{\circ})$ and $(347.59^{\circ},\,30.29^{\circ})$. The CIK model returned strokes $(\Delta l_{1},\Delta l_{2})$ of $(1.19,\,1.84)$, $(-1.45,\,0.60)$ and $(-1.21,\,1.86)$~mm. The octant lookup gave $c=0.65$, $0.41$ and $0.65$, $H=0.41$, $0.41$ and $0.45~\mathrm{mm}$, and $n_{c}=10.37$, $240.49$ and $11.15$. Figs.~\ref{fig:CIKNC-bend}(a)--(c) show the robot at its peak bend alongside the CIK backbone, projected onto the image with a pinhole camera model. The camera views the $Y_{\mathrm{exp}}$--$Z_{\mathrm{exp}}$ plane, so the tip $X_{\mathrm{exp}}$ offset is not visible. The variation of $\theta$ with the larger-magnitude stroke has RMSE/MAE of $2.80^{\circ}/2.24^{\circ}$, $2.29^{\circ}/1.53^{\circ}$ and $2.65^{\circ}/1.93^{\circ}$. The measured peak falls $1.78^{\circ}$, $0.68^{\circ}$ and $1.50^{\circ}$ below the model as shown in Figs.~\ref{fig:CIKNC-combined}(a)--(c). The measured backlash width exceeds the model value by about $0.29$ and $0.15~\mathrm{mm}$ in the CIK-NC1 and CIK-NC3 experiments and matches it in CIK-NC2. The $\phi_1$ RMSE was $2.97^{\circ}$--$8.31^{\circ}$ and the MAE $2.68^{\circ}$--$5.25^{\circ}$. It settles $2.57^{\circ}$ below, $3.14^{\circ}$ above and $4.07^{\circ}$ above the commanded value as shown in Figs.~\ref{fig:CIKNC-combined}(d)--(f).

Three experiments in three different octants were carried out to validate the CIK model in the with-catheter configuration. Values below are listed in the order CIK-C1--3. The desired poses were $(\phi_{1},\theta)=(282.46^{\circ},\,30.61^{\circ})$, $(22.26^{\circ},\,24.54^{\circ})$ and $(347.61^{\circ},\,30.17^{\circ})$. The CIK model returned strokes $(\Delta l_{1},\Delta l_{2})$ of $(1.94,\,3.00)$, $(-2.50,\,1.03)$ and $(-1.92,\,2.94)$~mm. The octant lookup gave $c=0.65$, $0.41$ and $0.65$, $H=0.60$, $0.54$ and $0.57~\mathrm{mm}$, and $n_{c}=1.56$, $1.77$ and $1.53$. Figs.~\ref{fig:CIKC-bend}(a)--(c) show the robot at its peak bend alongside the CIK backbone. The measured peak exceeds the model in all three experiments, the measured backlash width closely matches the model value, and the $\theta$ and $\phi_{1}$ errors shown in Fig.~\ref{fig:CIKC-combined} are listed in Table~\ref{tab:cik-mpiik}.

\begin{figure}[t]
    \centering
    \vspace{-4 pt}
    \includegraphics[width=0.95\linewidth]{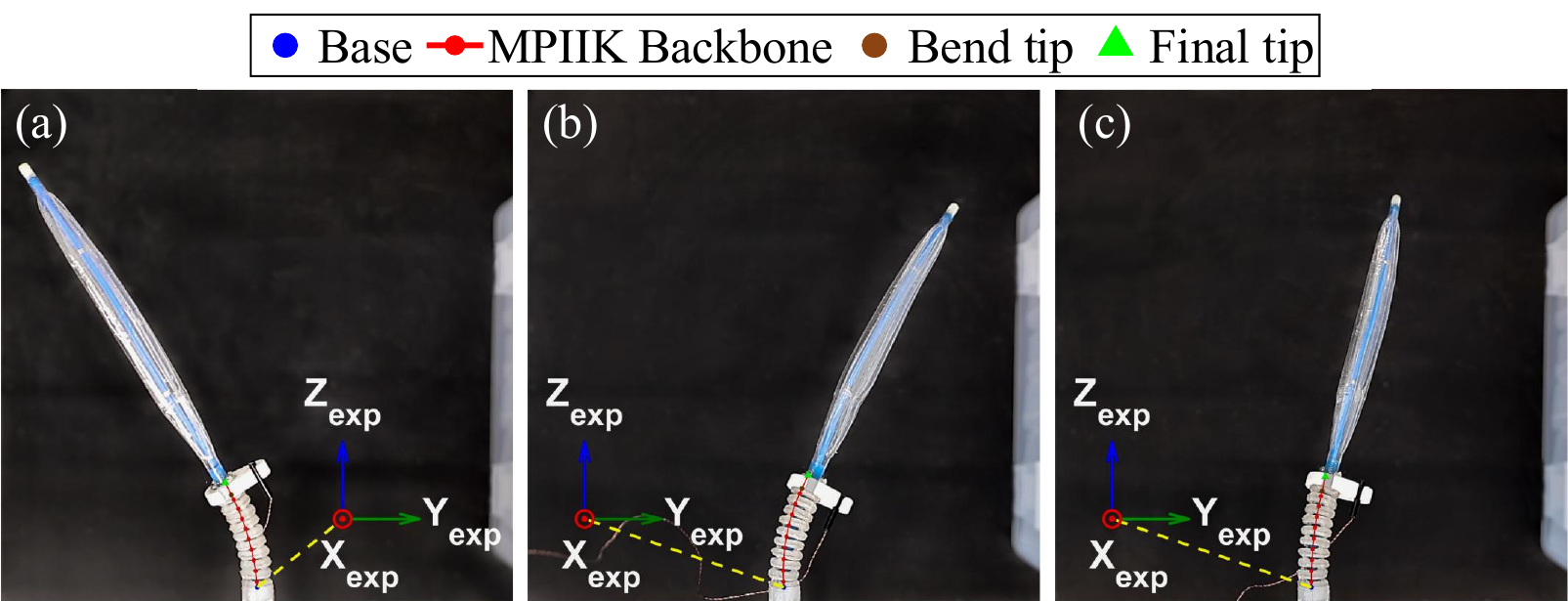}
    \vspace{-6 pt}
    \caption{Robot at peak bend with the MPIIK backbone in the MPIIK experiments with the catheter, (a) MPIIK-C4 $(\phi_{1}=318.20^{\circ},\ \theta=25.12^{\circ})$, (b) MPIIK-C5 $(\phi_{1}=102.34^{\circ},\ \theta=30.34^{\circ})$, and (c) MPIIK-C6 $(\phi_{1}=125.27^{\circ},\ \theta=20.50^{\circ})$.}
    \vspace{-8 pt}
    \label{fig:MPIIK-bend}
\end{figure}
\begin{figure}[t]
    \centering
    \vspace{-4 pt}
    \includegraphics[width=0.95\linewidth]{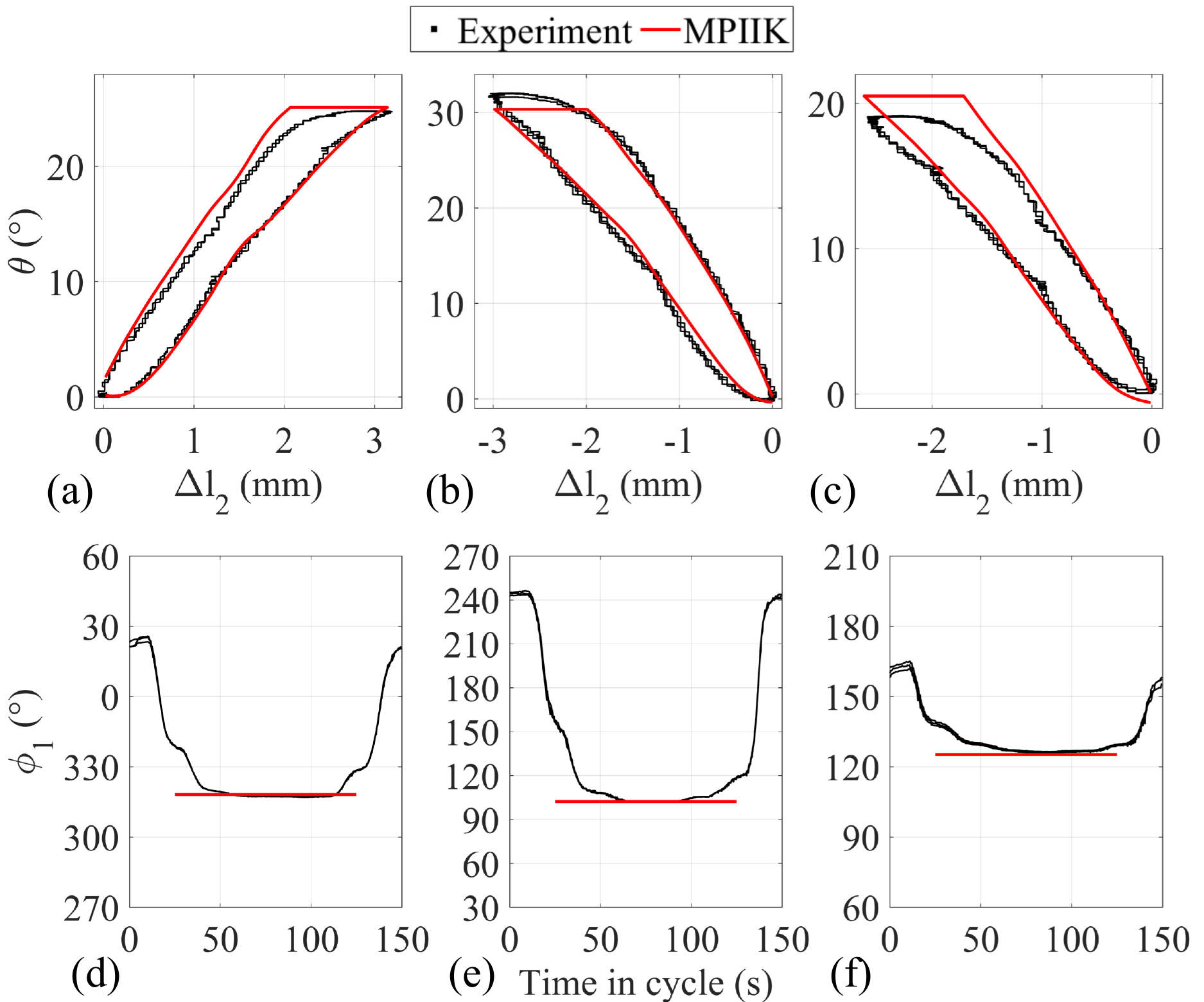}
    \vspace{-6 pt}
    \caption{MPIIK experiments with the catheter, (a)--(c) bending angle ($\theta$) against the larger-magnitude tendon stroke and (d)--(f) bending plane ($\phi_{1}$) over actuation cycles in MPIIK-C4, MPIIK-C5 and MPIIK-C6, respectively.}
    \vspace{-8 pt}
    \label{fig:MPIIK-combined}
\end{figure}
Six experiments were carried out to validate the MPIIK model in the with-catheter configuration, MPIIK-C1--3 at the CIK-C1--3 targets for a direct comparison and MPIIK-C4--6 at new targets in two octants. The loop coefficient of Eq.~\eqref{eq:ikmpi-coeff} was set using the CIK experiments with the catheter, so MPIIK-C4--6 are independent of this identification. The resulting values were $\lambda_{0}=0.6457$ and $\lambda_{1}=0.347$, and $\lambda$ was limited to $[0.70,\,1.00]$.

Table~\ref{tab:cik-mpiik} compares MPIIK-C1--3 with CIK-C1--3 on their common targets, with the differences signed as measured minus commanded. The MPIIK model reduced the $\theta$ RMSE and MAE in the first and third targets, while both increased in the second. Its peak $\theta$ differences remained within $0.81^{\circ}$ of the targets, compared with $1.89^{\circ}$--$2.83^{\circ}$ for the CIK model, although these peak values are partly by construction, since $\lambda$ was identified from the CIK experiments at these targets. The bending plane is set by the same CIK solution in both models (Eq.~\eqref{eq:ikmpi-combine}), and its errors are listed in the same table.

Values below are listed in the order MPIIK-C4 to MPIIK-C6. The desired poses were
$(\phi_{1},\theta)=(318.20^{\circ},\,25.12^{\circ})$,
$(102.34^{\circ},\,30.34^{\circ})$ and $(125.27^{\circ},\,20.50^{\circ})$. The resulting strokes $(\Delta l_{1},\Delta l_{2})$ were $(-0.18,\,3.14)$, $(-1.93,\,-2.98)$ and $(-0.45,\,-2.62)$~mm, with loop coefficients $\lambda=0.955$, $0.940$ and $0.896$. Figs.~\ref{fig:MPIIK-bend}(a)--(c) show the robot at its peak bend alongside the MPIIK backbone. The governing bank entries were $315.00^{\circ}$, $109.44^{\circ}$ and $135.00^{\circ}$ ($\omega_{\rm lo}=0.87$, $\omega_{\rm hi}=0.59$ and $\omega_{\rm hi}=0.62$).  The measured peak lies $0.33^{\circ}$ below the MPIIK prediction in the first experiment. It exceeds the prediction by $1.64^{\circ}$ in the second and falls $1.35^{\circ}$ below it in the third as shown in Figs.~\ref{fig:MPIIK-combined}(a)--(c). The measured hysteresis loop follows the model loop with RMSE/MAE of $1.78^{\circ}/1.27^{\circ}$, $1.56^{\circ}/1.11^{\circ}$ and $2.89^{\circ}/2.05^{\circ}$. The bending plane RMSE was $4.72^{\circ}$--$15.01^{\circ}$ and the MAE $3.22^{\circ}$--$7.99^{\circ}$. It settles $0.71^{\circ}$ below, $0.23^{\circ}$ below and $1.29^{\circ}$ above the commanded value as shown in Figs.~\ref{fig:MPIIK-combined}(d)--(f).

\begin{figure}[t]
    \centering
    \vspace{-4 pt}
    \includegraphics[width=1\linewidth]{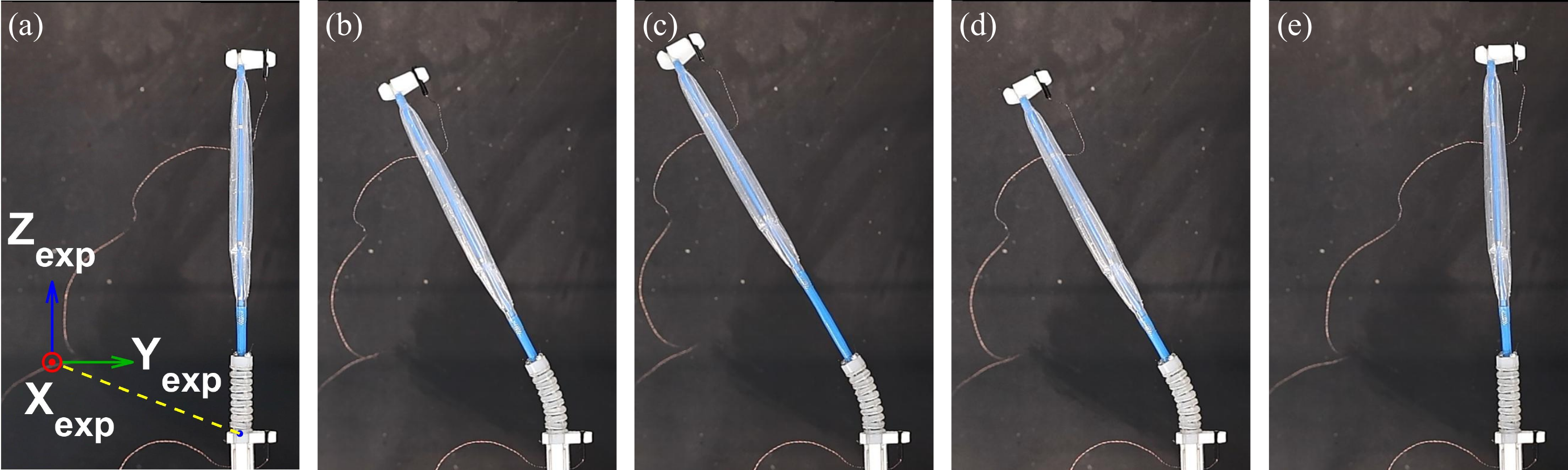}
    \vspace{-16 pt}
    \caption{Stages of TIK-C1 $(X,Y,Z)_{\mathrm{exp}}=(12.33,\,-55.99,\,134.36)$~mm, (a) initial position, (b) bent to the commanded angle, (c) catheter advanced to the target, (d) catheter retracted, and (e) returned to the initial position.}
    \vspace{-8 pt}
    \label{fig:TIKC1-bend}
\end{figure}

\begin{figure}[t]
    \centering
    \vspace{-4 pt}
    \includegraphics[width=1\linewidth]{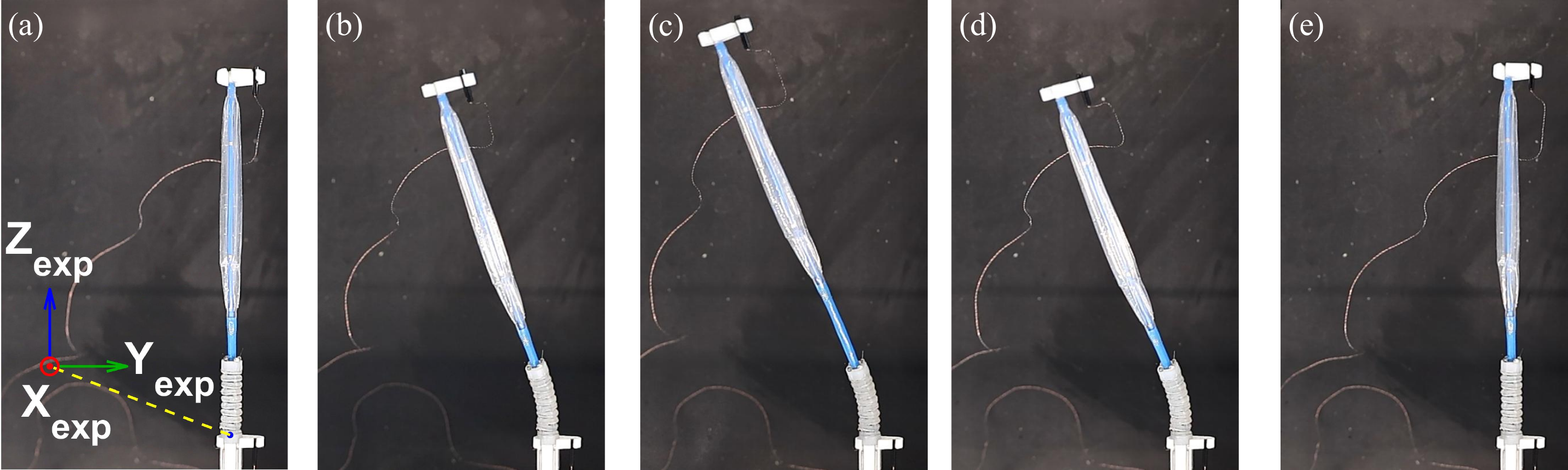}
    \vspace{-16 pt}
    \caption{Stages of TIK-C2 $(X,Y,Z)_{\mathrm{exp}}=(44.48,\,-34.87,\,131.08)$~mm, (a) initial position, (b) bent to the commanded angle, (c) catheter advanced to the target, (d) catheter retracted, and (e) returned to the initial position.}
    \vspace{-8 pt}
    \label{fig:TIKC2-bend}
\end{figure}

\subsection{Task-Space Trajectory Tracking}
\label{task:experiment}

Two experiments were carried out to validate the TIK model in the with-catheter configuration. In both, the robot bends from the initial position to the commanded angle, the catheter advances to the target and retracts, and the joint returns to the initial position, as shown in Figs.~\ref{fig:TIKC1-bend} and~\ref{fig:TIKC2-bend}. The EM trackers are positioned $8~\mathrm{mm}$ from the disk origin along $Y_{\mathrm{exp}}$.

\begin{figure}[t]
    \centering
    \vspace{-4 pt}
    \includegraphics[width=1\linewidth]{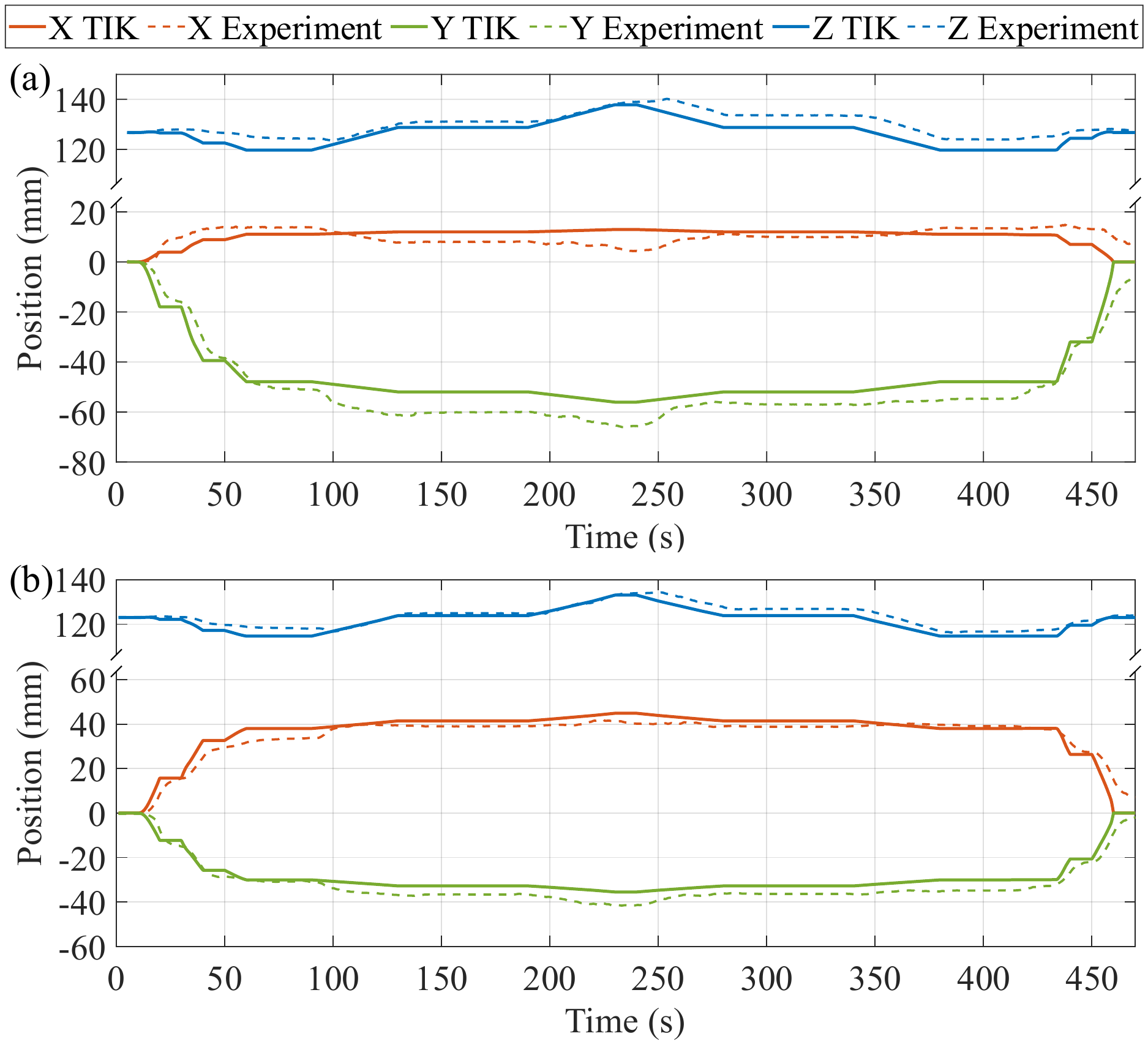}
    \vspace{-16 pt}
    \caption{Modeled (TIK) and measured sensor positions along $X_{\mathrm{exp}}$, $Y_{\mathrm{exp}}$ and $Z_{\mathrm{exp}}$ over time, (a) TIK-C1, and (b) TIK-C2. Positions are relative to the sensor-corrected origin, which is $8~\mathrm{mm}$ from the robot (disk) origin along $+Y_{\mathrm{exp}}$.}
    
    \vspace{-8 pt}
    \label{fig:TIKC-XYZ}
\end{figure}

\begin{figure}[t]
    \centering
    \vspace{-4 pt}
    \includegraphics[width=1\linewidth]{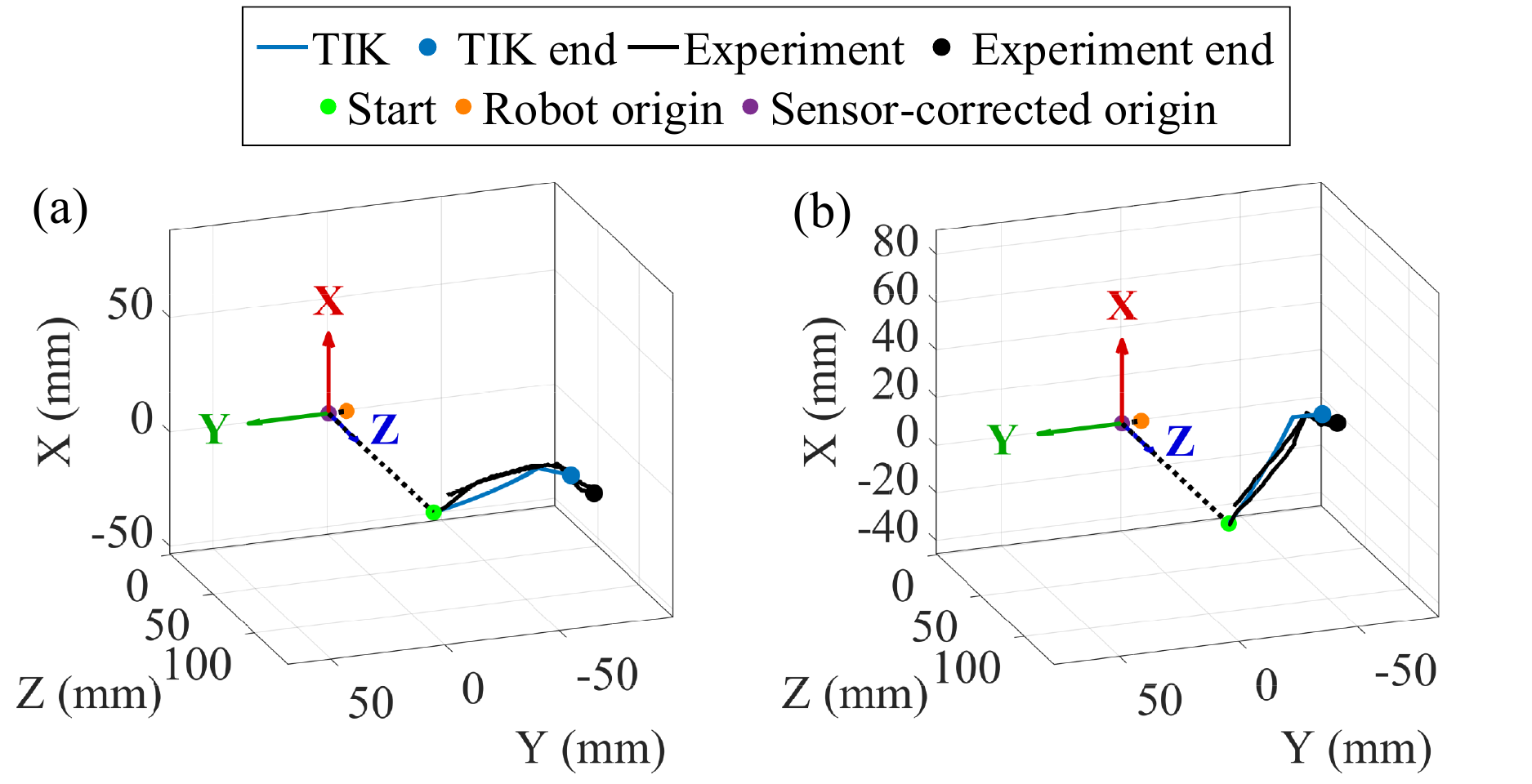}
    \vspace{-16 pt}

    \caption{Modeled (TIK) and measured sensor trajectories for the full sequence, (a) TIK-C1, and (b) TIK-C2. The origins are defined in Fig.~\ref{fig:TIKC-XYZ}.}
    
    \vspace{-8 pt}
    \label{fig:TIK-3D}
\end{figure}

All values below are given in the order of Experiments TIK-C1 and TIK-C2. The desired tip positions in the experimental frame, measured from the robot origin, were $(X,Y,Z)=(12.33,\,-55.99,\,134.36)$ and $(44.48,\,-34.87,\,131.08)$~mm. The TIK model returned strokes $(\Delta l_{1},\Delta l_{2})$ of $(1.60,\,2.48)$ and $(-0.37,\,3.03)$~mm and prismatic advances of $20.00$ and $20.44~\mathrm{mm}$, corresponding to target poses $(\phi_{1}^{\ast},\theta^{\ast})$ of $(282.42^{\circ},\,25.00^{\circ})$ and $(321.91^{\circ},\,25.28^{\circ})$. The MPIIK model converted these poses into the executed strokes. Each advance was executed in two equal steps using the adaptive grasping mechanism. Comparing the tip displacement over each cycle with its commanded stroke, the extension cycles fell short by 0.36--0.92~mm along the commanded axis, a total shortfall of 1.57 and 1.09~mm, consistent with a small slip of the catheter in the gripper. During retraction, the second cycle fell short by 0.72~mm in both experiments, whereas the first fell short by 2.08 and 2.01~mm, consistent with backlash when the lead-screw stage reverses. The modeled and measured sensor positions along each axis are compared over time in Fig.~\ref{fig:TIKC-XYZ}, and the per-axis errors are given in Table~\ref{tab:TIK-tab}, with the full trajectory in Fig.~\ref{fig:TIK-3D}. The trajectory RMSE/MAE against the model were $8.65/8.36$ and $5.74/5.46~\mathrm{mm}$.

The position errors are measured at the catheter tip and therefore reflect the angular errors of the bending joint amplified over the distal length. At the start of TIK-C1 and TIK-C2, the sensors measured base-to-tip distances of $126.75$ and $123.00~\mathrm{mm}$. Subtracting the $22.5~\mathrm{mm}$ joint length, the catheter tip lies about $100~\mathrm{mm}$ beyond the bending joint, so an angular error of $1^{\circ}$ at the joint corresponds to a tip displacement of about $1.8~\mathrm{mm}$. Furthermore, catheter flexibility adds further deviation along this unsupported length.

\section{Discussion}
\label{sec:Discussion}

The compliance and hysteresis parameters ($n_{c}$, $H$, the MPI loop bank and $\lambda$) are identified from the forward kinematic sweeps and the CIK experiments. Their predictive value is shown by the CIK targets between the calibrated directions, the held-out MPIIK-C4--6 and TIK-C1--2 targets and the leave-one-out tests. The MPI-based models capture the lens-shaped loop, which the constant-width backlash of the CFK model cannot follow. Interpolating the lookup added more error without the catheter, where $n_{c}$ changes sharply between neighboring directions. The remaining errors likely stem from disk machining errors and imperfect tendon pretensioning. The joint reached about $48^{\circ}$ with the catheter, below the $90^{\circ}$ required for extreme angulation, and more disks can extend this range. Of the designed $70~\mathrm{mm}$ catheter advancement, $20~\mathrm{mm}$ was demonstrated in two grasp-and-advance steps. Longer advances repeat these steps but slip may accumulate. The tip sensor alone cannot separate slip from catheter deflection. Commissural alignment also requires axial rotation to set the valve roll, and all experiments were performed in open loop on the bench.

In this prototype the bending joint is mounted directly on the actuation unit for bench validation (Fig.~\ref{fig:TAVR}). In a transfemoral device, the joint would sit at the distal end of a long catheter, where tendon--sheath friction increases the hysteresis~\cite{11024203}. The routing length enters the models  through the actuation curvature, so the octant lookup and $\lambda$ can be re-identified in that configuration by repeating the forward kinematic sweeps and the CIK experiments. In clinical use, the delivery system would also track over a stiff guidewire anchored in the left ventricle. The guidewire guides the advance but does not ensure coaxial alignment, and its stiffness and friction would change the hysteresis. The same procedure therefore applies with the guidewire inserted and after reassembly or a change of tendon pretension or catheter. Since crossing the aortic arch requires a larger bending range and axial rotation, phantom experiments were deferred until these are added.

\begin{table}[!t]
\renewcommand{\arraystretch}{1.05}
\setlength{\tabcolsep}{4pt}
\caption{Task-Space Trajectory Tracking Error Metrics}
\label{tab:TIK-tab}
\centering
\footnotesize
\begin{tabular}{|c|r|r|r|r|}
\hline
\multirow{3}{*}{Axis}
  & \multicolumn{2}{c|}{TIK-C1}
  & \multicolumn{2}{c|}{TIK-C2} \\
\cline{2-5}
  & \multicolumn{1}{c|}{RMSE}
  & \multicolumn{1}{c|}{MAE}
  & \multicolumn{1}{c|}{RMSE}
  & \multicolumn{1}{c|}{MAE} \\
  & \multicolumn{1}{c|}{(mm)}
  & \multicolumn{1}{c|}{(mm)}
  & \multicolumn{1}{c|}{(mm)}
  & \multicolumn{1}{c|}{(mm)} \\
\hline
$X_{\mathrm{exp}}$ & 4.10 & 3.50 & 3.47 & 2.79 \\
$Y_{\mathrm{exp}}$ & 6.57 & 5.99 & 3.89 & 3.56 \\
$Z_{\mathrm{exp}}$ & 3.84 & 3.37 & 2.40 & 2.01 \\
\hline
\end{tabular}
\end{table}

\section{Conclusions}
\label{sec:Conclusions}

This paper presented a prototype robotic transcatheter delivery system for TAVR and evaluated its kinematic and hysteresis models on the bench in both without- and with-catheter configurations. The GFK model followed the measured bending angle at small angles without the catheter and predicted the bending plane in both configurations. The modified octant lookup of the compliance-corrected models, calibrated at discrete bending directions, compensates for imperfections of the fabricated system that the geometric model cannot represent, such as direction-dependent stiffness and backlash. The compliance-corrected models predicted the bending angle well below the onset of saturation and the bending plane in both configurations. The MPI-based models performed better because they capture the shape of the measured hysteresis loop, which neither a simple play nor a classical PI model reproduces. With the catheter, the CIK model achieved $\theta$ RMSE values between $2.55^{\circ}$ and $3.96^{\circ}$, whereas the MPIIK model achieved values between $1.56^{\circ}$ and $3.59^{\circ}$. The task-space experiments showed that the bending and prismatic joints work together to reach a target position, with trajectory RMSE values of $5.74$ and $8.65~\mathrm{mm}$. Overall, the omnidirectional bending joint and the adaptive grasping prismatic joint worked together as designed on the bench and supported the proposed models, which shows their potential for further development toward clinical TAVR delivery. Future work will add disks to extend the bending range, an axial-rotation DOF, and closed-loop control, followed by phantom experiments.

\bibliographystyle{IEEEtran}
\bibliography{main,ieeebstctl}

\vfill

\end{document}